\documentclass{article}

\usepackage[main, final]{neurips_2026}

\usepackage[utf8]{inputenc} 
\usepackage[T1]{fontenc}    
\usepackage{url}            
\usepackage{booktabs}       
\usepackage{amsfonts}       
\usepackage{nicefrac}       
\usepackage{microtype}      
\usepackage{color}
\usepackage[table]{xcolor}
\usepackage{multirow}
\usepackage{graphicx}
\usepackage{amsmath}
\usepackage{amsthm}
\usepackage{amssymb}
\usepackage{mathtools}
\usepackage{makecell}
\usepackage{subcaption}
\usepackage{pifont}
\usepackage{wrapfig}
\definecolor{citecolor}{HTML}{0071BC}
\definecolor{linkcolor}{HTML}{ED1C24}
\usepackage[pagebackref=false, 
            breaklinks=true,
            letterpaper=true,
            colorlinks,
            citecolor=citecolor, 
            linkcolor=linkcolor, 
            bookmarks=false]{hyperref}

\newtheorem{theorem}{Theorem}
\newtheorem{assumption}{Assumption}
\newtheorem{lemma}{Lemma}
\theoremstyle{remark}
\newtheorem{remark}{Remark}

\DeclareMathOperator{\KL}{KL}
\DeclareMathOperator{\TV}{TV}
\newcommand{\E}{\mathbb{E}}
\newcommand{\Vocab}{\mathcal{V}}
\newcommand{\DeltaV}{\Delta(\Vocab)}
\newcommand{\Lloft}{\mathcal{L}_{\mathrm{LoFT}}}

\usepackage[capitalise]{cleveref}
\crefname{table}{Tab.}{Tabs.}
\Crefname{table}{Tab.}{Tabs.}
\crefname{figure}{Fig.}{Figs.}
\Crefname{figure}{Fig.}{Figs.}
\crefname{equation}{Eq.}{Eqs.}
\Crefname{equation}{Eq.}{Eqs.}
\crefname{section}{Sec.}{Secs.}
\Crefname{section}{Sec.}{Secs.}
\crefname{subsection}{Sec.}{Secs.}
\Crefname{subsection}{Sec.}{Secs.}
\crefname{subsubsection}{Sec.}{Secs.}
\Crefname{subsubsection}{Sec.}{Secs.}

\definecolor{mygray}{gray}{.92}
\definecolor{lightgray}{gray}{0.8}
\definecolor{mygreen}{rgb}{0, 0.69, 0.31}
\definecolor{citecolor}{HTML}{0071BC}
\definecolor{linkcolor}{HTML}{ED1C24}
\definecolor{darkergreen}{RGB}{21, 152, 56}
\definecolor{red2}{RGB}{252, 54, 65}

\newcommand{\yes}{\textcolor{darkergreen}{\ding{52}}}

\newcommand{\ours}{FlashPruner}
\newcommand{\oursToken}{FlashPruner}

\newcommand{\tablestyle}[2]{
  \setlength{\tabcolsep}{#1}
  \renewcommand{\arraystretch}{#2}
}

\title{Fewer Tokens, Fewer Layers: \\Efficient Vision Token Pruning and On-Policy Distillation to Accelerate VLMs}

\author{%
Shuai Wang$^1$, Shitong Shao$^1$, Qi Xuan$^2$, Zhaowei Zhu$^3$, Jiaheng Wei$^1$ \\
$^1$ The Hong Kong University of Science and Technology (Guangzhou) \\
$^2$ Zhejiang University of Technology \quad $^3$ Docta.ai \\
\texttt{swang190@connect.hkust-gz.edu.cn} \\
\quad \\
\url{https://github.com/SakurajimaMaiii/FlashPruner}
}

\begin{document}
\maketitle
\begin{abstract}
Vision-language models (VLMs) have achieved remarkable progress. However, processing high-resolution images and long videos generates a massive number of vision tokens, creating a severe inference bottleneck due to the quadratic complexity of attention mechanisms. Previous efforts to mitigate this issue have primarily focused on accelerating the prefill stage by reducing the number of vision tokens, often yielding limited practical speedups while neglecting the increasingly time-consuming decoding stage when the generated response is long. In addition, existing approaches heavily rely on attention maps or similarity maps that are not compatible with efficient attention implementations. To comprehensively address these limitations, we first propose \textbf{FlashPruner}, a lightweight module that selects the most helpful vision tokens without relying on attention maps, significantly reducing prefill time. For the decoding stage, we adopt self-speculative decoding and theoretically prove that on-policy distillation guarantees a lower bound for the speculative acceptance rate. Guided by this formulation, we introduce \textbf{LoFT}, an on-policy distillation method that effectively trains a highly reliable and efficient draft model including FlashPruner and early layers of the language model. Extensive experiments demonstrate that after training with LoFT, FlashPruner achieves substantial inference speedups while preserving task performance. Notably, on MVBench, FlashPruner improves the time-to-first-token by 1.5$\times$ and decoding speed by 2$\times$, maintaining 96.8\% relative accuracy with only 10\% vision tokens.
\end{abstract}
\vspace{-1.5em}
\begin{figure}[!h]
    \centering
    \includegraphics[width=\linewidth]{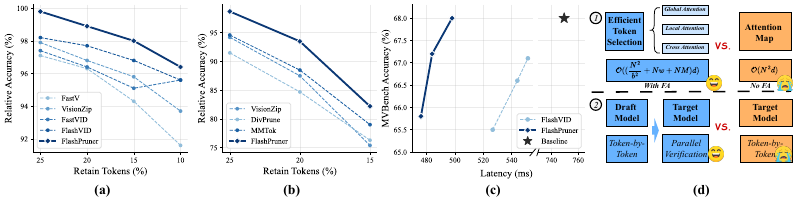}
    \vspace{-.5em}
    \caption{Overall results on video \textbf{(a)} and image \textbf{(b)} benchmarks of different approaches with various retained token ratios. \textbf{(c)} presents latency and performance comparison on the proposed \oursToken{} and FlashVID under different retained tokens. \textbf{(d)} shows the highlight of \textbf{\oursToken{}} in prefill (\ding{192}) and decoding stage (\ding{193}) during inference. FA denotes FlashAttention.}
    \vspace{-1em}
    \label{fig:perf_overall}
\end{figure}
\section{Introduction}
Vision-language models (VLMs) have made significant progress on various vision-language tasks, such as visual reasoning, document understanding, and video understanding~\citep{qwen2p5-vl,liu2023visual}. While powerful and effective, VLMs typically have large parameter counts. As a result, deploying VLMs in real-world applications is challenging due to the substantial computational and GPU memory resources required. Inference acceleration for VLMs has become an important practical research direction.

The typical VLMs include three parts: a vision encoder such as CLIP~\citep{radford2021learning}, a projector and a language model (LM)~\citep{gpt3,qwen3}. Given vision inputs, the vision encoder and projector first encode them into a sequence of vision tokens. After that, combining the embeddings of text tokens, they are fed into the LM to generate text tokens. The computational complexity of attention~\citep{transformer}, the core module of transformer architectures, increases quadratically with the number of tokens and requires substantial computation and GPU memory, especially for long sequences. Therefore, reducing the number of tokens, also known as token pruning, is an effective way to accelerate VLMs by shortening the sequence length for attention computation~\citep{fastv,visionzip,flashvid}. The most widely studied approach for VLMs is vision token pruning, because the number of vision tokens is usually greater than textual tokens and often contains more redundant information, especially in high-resolution images and long videos.

Motivated by this, a series of approaches have been proposed to reduce vision tokens by dropping redundant tokens using attention map information~\citep{fastv,visionzip,baek2026agilepruner}, spatiotemporal relationships and redundancy in videos~\citep{flashvid} to accelerate the inference of VLMs. Despite these effective approaches, they suffer from two limitations. The \textbf{first} is that many approaches rely on the attention map to prune vision tokens. Although effective, fetching the attention map is not compatible with FlashAttention~\citep{dao2022flashattention}, which is widely used in modern large-scale model training and inference. This leads to a failure to achieve speedups comparable to their theoretical gains. In addition, attention maps also suffer from internal bias toward the end of the visual sequence~\citep{chen2025variation}. \textbf{Second}, almost all methods focus on acceleration at the \textit{prefill} stage. However, as we show in experiments, the time cost of the \textit{decoding} stage is not negligible, especially in chain-of-thought prompts~\citep{cot} (CoT) and reasoning models~\citep{qwen3-vl}.

To mitigate the prefill bottleneck, we introduce \textbf{\oursToken{}}, a lightweight pruning block placed after the VLM projector to select task-relevant vision tokens. Unlike attention- or similarity-based pruning methods, \oursToken{} does not require accessing attention maps and is therefore compatible with efficient attention kernels on modern GPUs. To further accelerate decoding, we first analyze self-speculative decoding~\citep{elhoushi2024layerskip,leviathan2023fast} and show that, under the standard stochastic acceptance rule, controlling the divergence between the early-exit draft distribution and the full-model target distribution yields a lower bound on the expected acceptance rate (see Theorem~\ref{thm:accept_rate}). This motivates training a stronger draft model rather than directly applying early-exit decoding. We therefore propose fewer \textbf{l}ayers and t\textbf{o}kens \textbf{f}ine-\textbf{t}uning (\textbf{LoFT}), an on-policy distillation method that aligns both the early-exit draft branch and the full-depth pruned-token branch with the teacher on student-generated prefixes. LoFT reduces the gap between teacher-forcing training and autoregressive inference, and improves the model's ability to perform tasks from pruned vision tokens. At inference time, the trained early layers act as the draft model and the full language model serves as the target model, enabling effective self-speculative decoding in the decoding stage.

Extensive experiments on multiple image and video understanding benchmarks validate the effectiveness of the proposed method. Notably, on image understanding benchmarks, \ours{} preserves 82.2\% relative accuracy on five benchmarks with retained 5\% vision tokens for Qwen2.5-VL-7B~\citep{qwen2p5-vl}, significantly outperforming previous state-of-the-art approaches. As for video understanding tasks, with only 10\% vision tokens, \ours{} maintains 96.4\% relative accuracy average over four benchmarks. In terms of efficiency, at the prefill stage, \ours{} accelerates the prefill stage by 5.3$\times$ for the language model with negligible token pruning time cost. At decoding, \ours{} achieves 2$\times$ decoding speedup while most previous methods do not accelerate it. These results demonstrate significant improvements over previous state-of-the-art methods in terms of both accuracy and speed.

To summarize, our contributions are as follows:

$\bullet$ We identify that existing vision token pruning methods often rely on full attention or similarity maps, limiting practical efficiency. We propose FlashPruner, a hybrid sparse-attention pruner that efficiently selects informative vision tokens and accelerates both prefill and decoding.

$\bullet$ We show that on-policy draft--target alignment yields a lower bound on the expected acceptance rate under bounded KL divergence and transfer assumptions. Based on this insight, we propose LoFT to train effective early-layer draft models for self-speculative decoding.

$\bullet$ Experiments show that FlashPruner with LoFT achieves 5.3$\times$ prefill and 2$\times$ decoding speedups, while retaining 82.2\% relative accuracy on image benchmarks with 5\% tokens and 96.4\% on video benchmarks with 10\% tokens on Qwen2.5-VL-7B.

\begin{figure}
    \centering
    \includegraphics[width=\linewidth]{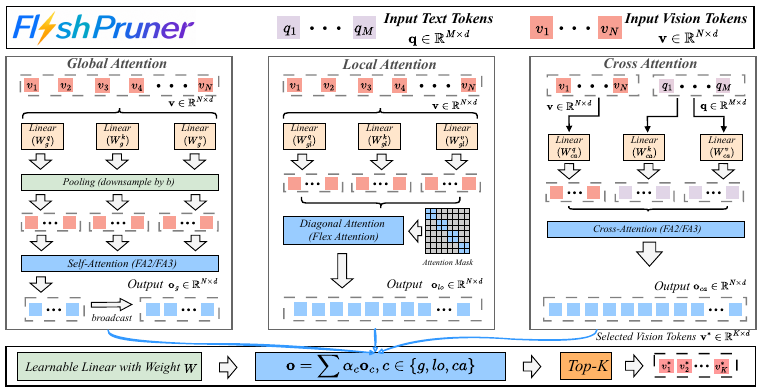}
    \vspace{-1.5em}
    \caption{\textbf{The architecture of \oursToken}. \oursToken{} includes three parts: global attention modeling, local attention modeling and cross attention between text query and vision tokens. By \oursToken, we obtain the score for each vision token in $\mathbf{v}$ and select the top-K tokens $\mathbf{v}^{*}$ to feed the language model. $\alpha_c$ is a learnable parameter. See~\cref{sec:method_pruner} for details.}
    \vspace{-1.5em}
    \label{fig:pruner_arch}
\end{figure}
\section{Preliminaries}
\paragraph{VLM architecture and inference.}
Modern VLMs~\citep{liu2023visual,qwen2p5-vl,internvl3p5} are usually comprised of a vision encoder $f\left(\cdot\right)$, a projector $g\left(\cdot\right)$, and a language model $p_{\theta}$ parameterized by $\theta$. During inference, VLMs first encode visual inputs $\mathbf{x}$ as a sequence of $N$ vision tokens $\mathbf{v}=[v_1,\dots,v_{N}]=g\left(f\left(\mathbf{x}\right)\right)\in \mathbb{R}^{N \times d}$, where $d$ is the feature dimension. The embedding $\mathbf{q}$ of the text input is usually a sequence of $M$ text tokens, i.e., $\mathbf{q}=[q_1,\dots,q_M]\in \mathbb{R}^{M\times d}$. These two groups of tokens are concatenated and fed into $p_{\theta}$ to generate a sequence of text tokens $\mathbf{y}=\left[ y_1,\dots,y_L \right] \in \mathbb{R}^{L\times V}$ where $V$ is vocabulary size and $L$ is the length of generated text tokens. In practice, the iterative generation process is composed of two stages: prefill and decoding~\citep{zhong2024distserve}. At the prefill stage, the language model $p_{\theta}$ deals with the sequence $[\mathbf{v},\mathbf{q}]$ and generates the first token $y_1$ in one step. In the decoding stage, each decoding step only generates one new token, i.e., at the $\ell$-th step, $y_{\ell} \sim p_{\theta}\!\left(\cdot \mid \mathbf{v}, \mathbf{q}, \mathbf{y}_{<\ell}\right)$.

The distinct computational characteristics of the two phases lead to significant differences. When dealing with multiple tokens, the prefill stage tends to be computation-bound. The time cost of prefill highly depends on the number of input tokens. In contrast, LMs usually generate one token per step in the decoding stage, making the process constrained by the memory bandwidth of GPUs.
\paragraph{Speculative decoding.}
To improve the decoding speed of autoregressive models, speculative decoding~\citep{leviathan2023fast} is proposed to improve decoding efficiency without performance degradation. The standard speculative decoding includes two models: a draft model and a target model. At each decoding step, the draft model first generates $\gamma$ draft tokens from a given input in an autoregressive manner. After that, the target model validates the generated $\gamma$ draft tokens in a \textit{parallel} way to determine whether the generated tokens by the draft should be accepted.

\section{Method}
\subsection{Efficient and Effective Token Pruning using \oursToken}
\label{sec:method_pruner}
The prefill stage is computation-bound, therefore reducing the number of input tokens significantly accelerates prefill. Previous work mainly focuses on post-hoc approaches to reduce the number of vision tokens by selecting or merging them. The attention map plays an important role in their methods~\citep{fastv,flashvid}. However, fetching the attention map is not compatible with FlashAttention~\citep{dao2022flashattention}, which has been widely adopted to effectively accelerate attention computation and has become the de facto standard for attention implementation. In addition, the attention map also suffers from internal bias, which leads to unreliable token selection~\citep{chen2025variation}.

To address the above issues, we design \oursToken{} $h$ parameterized by $\varphi$ to reduce the number of vision tokens. Our goal is to design efficient and effective token selection modules to reduce the number of vision tokens while being highly efficient on modern hardware. The overview architecture of \oursToken{} is presented in~\cref{fig:pruner_arch}. Our \oursToken{} includes three parts: global attention modeling to learn global relevance among all vision tokens, local attention to capture adjacent vision token redundancy, and cross attention to analyze relevance between the input text query and vision tokens. We use $W$ with superscript $\{q,k,v\}$ to denote learnable weights for query, key, and value in the attention block, and different subscripts $\{g,lo,ca\}$ denote weights for different modules.
\begin{figure}[t]
    \centering
    \includegraphics[width=\textwidth]{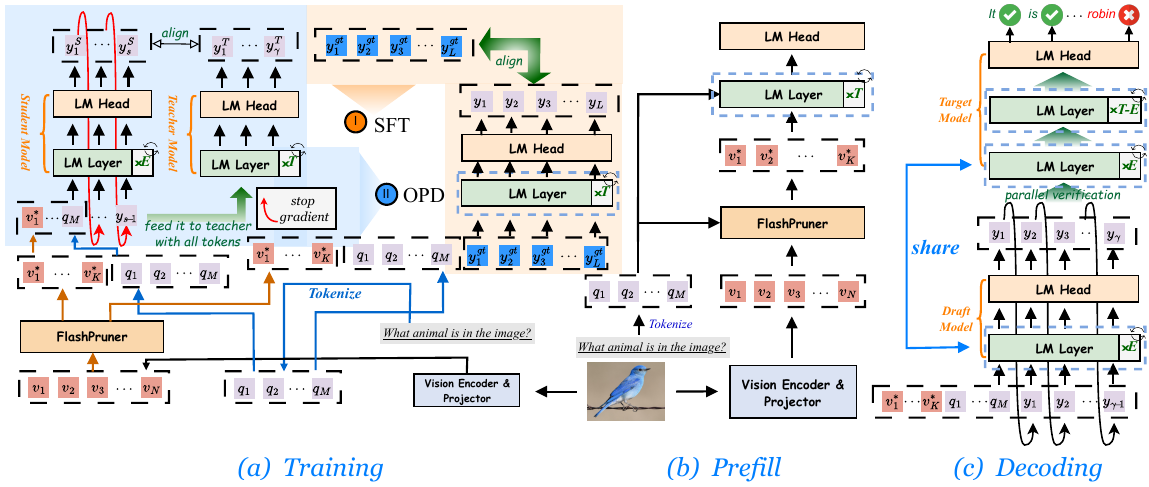}   
    \vspace{-1.5em}
    \caption{\textbf{Overview of training and inference stage.} (a) demonstrates the pipeline of two-stage \textbf{training}. In the first stage, we fine-tune \oursToken{} with an additional labeled dataset to initialize \oursToken{}. In the second stage, we distill from outputs of all vision tokens to make the language model understand selected vision tokens by \oursToken{}. We randomly drop the later $T-E$ layers as the student model and feed it selected vision tokens. We use the frozen language model with $T$ layers as the teacher and feed it all vision tokens. During \textbf{inference}, in the prefill stage, \oursToken{} selects the most important $K$ vision tokens to reduce the number of vision tokens as shown in (b). During the decoding stage (c), we use the first $E$ layers of the language model as the draft model and the full $T$-layer model as the target model for self-speculative decoding.}
    \vspace{-1.5em}
    \label{fig:train_infer}
\end{figure}

The global attention module is designed to learn block-wise information with minimal overhead to capture the information of all vision tokens. By aggregating sequential blocks into block-level tokens, we obtain compressed vision tokens that capture the information of the entire visual inputs. Given a sequence of vision tokens $\mathbf{v}$ and pooling size $b$, we first project $\mathbf{v}$ to query, value, and key, and downsample them by $b$ to reduce the number of tokens. After that, the downsampled vision sequence is processed through a standard self-attention mechanism. The computation cost is $\mathcal{O}(\frac{N^2}{b^2}d)$, which is more efficient compared with computing attention with the original vision sequence $\mathbf{v}$. To be specific, the computation is formulated as follows
\begin{equation}
    \begin{gathered}
    \widetilde{\mathbf{Q}}_{g}=W_{g}^{q}\mathbf{v},\;
    \widetilde{\mathbf{K}}_{g}=W_{g}^{k}\mathbf{v},\;
    \widetilde{\mathbf{V}}_{g}=W_{g}^{v}\mathbf{v},\;\\
    \mathbf{Q}_{g},\mathbf{K}_{g},\mathbf{V}_{g} = \textrm{pooling}(\widetilde{\mathbf{Q}}_{g}),\textrm{pooling}(\widetilde{\mathbf{K}}_{g}),\textrm{pooling}(\widetilde{\mathbf{V}}_{g}),\\
    \widetilde{\mathbf{o}}_{g}=\textrm{softmax}\left(\mathbf{Q}_{g}\mathbf{K}_{g}^{T}/\sqrt{d}\right)\mathbf{V}_{g},\;
    \mathbf{o}_{(i-1)b+j}=\widetilde{\mathbf{o}}_i,
    \quad
    i=1,2,\dots,N/b,\quad j=1,2,\dots,b.
    \end{gathered}
\label{eq:global_attn}
\end{equation}
Besides global patterns, local patterns typically capture the redundancy between adjacent tokens in videos and images. We adopt local attention to capture it. Specifically, we only maintain a block with size $w$ and calculate self-attention in the block as follows
\begin{equation}
    \begin{gathered}
    \mathbf{Q}_{lo}=W_{lo}^{q}\mathbf{v},\;
    \mathbf{K}_{lo}=W_{lo}^{k}\mathbf{v},\;
    \mathbf{V}_{lo}=W_{lo}^{v}\mathbf{v},\\
    \mathbf{o}_{lo}=\textrm{softmax}\left(\mathbf{Q}_{lo}\mathbf{K}_{lo}^{T}/\sqrt{d}+\mathbf{M}\right)\mathbf{V}_{lo},\;
    M_{ij}=
        \begin{cases}
        0, & \left\lfloor \frac{i-1}{w} \right\rfloor = \left\lfloor \frac{j-1}{w} \right\rfloor.\\
        -\infty, & \text{otherwise}
        \end{cases}
    \end{gathered}
\label{eq:local_attn}
\end{equation}
The local attention introduces additional computation $\mathcal{O}(Nwd)$ in the attention, which is also smaller than computation on the whole sequence.

To model the similarity between the input text query and vision tokens, we introduce cross attention to obtain query-aware importance of vision tokens as follows
\begin{equation}
    \mathbf{Q}_{ca}=W_{ca}^{q}\mathbf{v},\;
    \mathbf{K}_{ca}=W_{ca}^{k}\mathbf{q},\;
    \mathbf{V}_{ca}=W_{ca}^{v}\mathbf{q},\;
    \mathbf{o}_{ca}=\textrm{softmax}\left(\mathbf{Q}_{ca}\mathbf{K}_{ca}^{T}/\sqrt{d}\right)\mathbf{V}_{ca}.
\end{equation}
It brings little additional computation $\mathcal{O}(NMd)$ due to $M\ll N$ in most cases.

The final output is acquired by $\mathbf{o} = \sum_{c \in \{ca, lo, g\}} \alpha_c\mathbf{o}_c$ where $\alpha_c\in (0,1)$ is a learnable parameter to control the importance of different parts, and we use a linear layer $W$ to get the score for each token $\mathbf{s} = W \mathbf{o} \in \mathbb{R}^{N}$. Then we choose $K$ tokens that have the highest $K$ scores. First, we select the top-K scores in $\mathbf{s}$ and get the index set $\mathcal{I}_K \subseteq \{1, 2, \dots, N\}$, which is the set of indices of the top $K$ highest scores. We then select the tokens and get $\mathbf{v}^{*}=[v^{*}_1,\dots,v^{*}_{K}] = \mathbf{v}[\mathcal{I}_K, :]$. $\mathbf{v}[\mathcal{I}_K, :]$ denotes selecting the tokens from $\mathbf{v}$ corresponding to the indices in $\mathcal{I}_K$. After vision token pruning, we concatenate the selected vision tokens $\mathbf{v}^* \in \mathbb{R}^{K \times d}$ and the embedding of the text query $\mathbf{q} \in \mathbb{R}^{M \times d}$ to feed forward to the LLM $p_{\theta}$, as shown in~\cref{fig:train_infer}(b). \oursToken{} introduces little parameters and we analyze efficiency of \oursToken{} in~\cref{sec:appendix_results_efficiency}.

\subsection{Self-speculative Decoding for Decoding Acceleration}
Most previous methods mainly focus on acceleration in the prefill stage. However, based on our experiments, the time cost of the decoding stage cannot be ignored, especially for long responses. We adopt self-speculative decoding~\citep{elhoushi2024layerskip} to improve decoding speed without additional parameters, unlike~\citep{shao2025growing,cai2024medusa} or separate draft models~\citep{li2024eagle}.

The overview of the decoding stage during inference is presented in~\cref{fig:train_infer}(c). For LMs with $T$ layers, we adopt self-speculative decoding with early exit layers~\citep{elhoushi2024layerskip}. At the decoding stage, we denote the first $E$ layers with an LM head as the \textit{draft} model and the entire language model as the \textit{target} model. During the decoding phase, we first use the draft model to perform standard autoregressive inference to generate $\gamma$ draft tokens. Then, we leverage the target model to predict the next token for each draft token in a \textit{single forward pass} for verification. Finally, we sample tokens following the principles in~\citep{leviathan2023fast} (see Algorithm 1 in~\citep{leviathan2023fast}). The key difference compared with LayerSkip~\citep{elhoushi2024layerskip} lies in the training approach: we use on-policy distillation, as shown below, to remove the gap between teacher-forcing training and autoregressive inference, unlike~\citep{elhoushi2024layerskip}.

Note that the verification stage critically only requires computing the remaining $T-E$ layers of the model that were not used in the draft stage. We re-use the KV cache of the first $E$ layers. To avoid redundant computation, we also save the query vectors in the $E$ layers for verification to directly continue from layer $E$ to the last layer $T$. Saving query vectors only in the $E$-th layer introduces little cache storage requirements, and a detailed analysis is included in~\cref{sec:appendix_results_efficiency}.
\subsection{Training}
\label{sec:method_train}
The training process is designed around the two inference-time roles of \ours{}. It must first select a compact set of vision tokens that preserves task-relevant information, and the resulting pruned-token VLM must then support self-speculative decoding, where an early-exit draft model proposes draft tokens and the full-layers target model verifies them. We therefore use a two-stage procedure: a supervised warm-up stage that initializes \oursToken{}, followed by LoFT, an acceptance-guided on-policy distillation stage derived from the lower bound below. The training process is illustrated in~\cref{fig:train_infer}(a). 

\paragraph{Stage 1: Warm-up.}
We first initialize \oursToken{} while keeping the original VLM fixed. Given visual input $\mathbf{x}$, text query $\mathbf{q}$, and label sequence $\mathbf{y}$, the vision encoder and projector produce vision tokens $\mathbf{v}=g(f(\mathbf{x}))$. The pruner $h_{\varphi}$ selects $K$ vision tokens from $\mathbf{v}$, and the frozen language model predicts the response conditioned on the selected vision tokens and the query. We optimize only $\varphi$ with the supervised objective
\begin{equation}
    \mathcal{L}_{\mathrm{SFT}}(\varphi)
    =
    -\sum_{\ell=1}^{|\mathbf{y}|}
    \log p_{\theta}
    \left(
        y_{\ell}
        \mid
        h_{\varphi}(\mathbf{v}),\mathbf{q},y_{<\ell}
    \right).
\end{equation}
We randomly sample the retention ratio $r$ from $\{5\%,10\%,15\%,20\%\}$ and set $K=\lfloor rN \rfloor$ to support different $r$ at the inference time. This stage does not yet optimize speculative decoding. Its role is to prevent the later on-policy stage from starting with random or unstable visual token selection.
\begin{table*}[t]
    \centering
    \caption{\textbf{Comparison on Qwen2.5-VL-7B.} Avg. are computed over first 5 datasets following~\citep{dong2026mmtok}. We \textbf{highlight} the best result with the same retained tokens.}
    \vspace{-0.6em}
    \tablestyle{5pt}{1.2}
    \resizebox{\textwidth}{!}
    {
        \begin{tabular}{lcccccccc}
            \toprule
            \textbf{Method} & \textbf{GQA} & \textbf{MMB} & \textbf{MME} & \textbf{POPE} & \textbf{VQA}$^{\text{Text}}$ & \textbf{SQA} & \textbf{OCRBench} & {\textbf{Avg.}}\\
            \midrule
            Metric & Acc. & Acc. & P+C & F1 & Acc. & Acc. & Acc. & Rel. Acc.(\%)\\ 
            \midrule
            \multicolumn{9}{c}{\cellcolor{mygray} \textit{100\% Tokens}} \\
            Qwen-2.5-VL-7B & 60.48 & 83.25 & 2327 & 86.16 & 77.72 & 87.46 & 83.80 & 100 \\         
            \midrule        
            \multicolumn{9}{c}{\cellcolor{mygray} \textit{Retain 20\% Tokens}} \\
            VisionZip & 56.80 & 80.33 & 2174 & 83.38 & 70.43 & 84.23 & 59.50 & 94.2 \\
            DivPrune & 56.70 & 76.98 & 2163 & 80.59 & 65.86 & 80.91 & 48.10 & 91.5 \\
            MMTok & 58.09 & 79.30 & 2217 & 82.38 & 70.49 & 81.61 & 59.60 & 94.6 \\
            \ours  & \textbf{60.20} & \textbf{82.91} & \textbf{2368} & \textbf{85.43} & \textbf{72.42} & \textbf{86.81} & \textbf{61.20} & \textbf{98.7} \\
            \midrule
    
            \multicolumn{9}{c}{\cellcolor{mygray} \textit{Retain 10\% Tokens}} \\         
            VisionZip & 52.47 & 75.60 & 2003 & 78.90 & 63.78 & 82.30 & 36.90 & 87.5 \\
            DivPrune & 53.43 & 72.85 & 1957 & 74.99 & 59.59 & 79.57 & 37.30 & 84.7 \\
            MMTok    & 55.09 & 74.74 & 2051 & 78.75 & 63.90 & 80.47 & 43.60 & 88.5 \\
            \ours   & \textbf{58.10} & \textbf{78.40} & \textbf{2184} & \textbf{83.14} & \textbf{67.26} & \textbf{84.88} & \textbf{45.30} & \textbf{93.5} \\ 

            \midrule
            \multicolumn{9}{c}{\cellcolor{mygray} \textit{Retain 5\% Tokens}} \\
            VisionZip & 46.28 & 67.53 & 1677 & 66.38 & 54.49 & 79.57 & 19.70 & 75.4 \\        
            DivPrune & 49.01 & 65.89 & 1739 & 68.45 & 52.02 & 77.05 & 24.90 & 76.3 \\
            MMTok & 50.66 & 65.89 & 1796 & 71.35 & 55.95 & 77.19 & 30.70 & 79.0 \\
            \ours   & \textbf{52.10} & \textbf{70.18} & \textbf{1832} & \textbf{74.63} & \textbf{58.64} & \textbf{82.40} & \textbf{33.80} & \textbf{82.2} \\
            \midrule
            \multicolumn{9}{c}{\cellcolor{mygray} \textit{0 Token}}\\
            Qwen-2.5-VL-7B & 31.84 & 20.10 & 935 & 0.00 & 38.93 & 71.10 & 1.80 & 33.8 \\
            \bottomrule
         \end{tabular}%
     }    
    \label{tab:exp_qwen2p5_7b_image}
\vspace{-1.5em}
\end{table*}
\vspace{-1em}
\paragraph{Acceptance optimization for self-speculative decoding.}
After token pruning, the main question is how to make the first $E$ layers a useful draft model. Let $T$ be the total number of language-model layers. During self-speculative decoding, the first $E$ layers generate $\gamma$ draft tokens autoregressively, and the full $T$-layer model verifies these draft tokens in parallel. For a draft position $i$, let $q_i$ be the draft distribution produced by the early-exit model and let $p_i$ be the verifier distribution produced by the full model, both conditioned on the same pruned vision tokens and the same accepted prefix. Under the standard stochastic speculative decoding rule, the expected accepted prefix length is controlled by the distance between $q_i$ and $p_i$. This gives the following training target.

\begingroup
\renewcommand{\theHtheorem}{sst.\arabic{theorem}}
\begin{theorem}[Lower bound of acceptance rate]
\label{thm:accept_rate}
Let $A_{\gamma}$ denote the accepted prefix length among $\gamma$ draft tokens, and define the acceptance rate as $A_{\gamma}/\gamma$. Assume that self-speculative decoding uses the standard stochastic acceptance rule after all decoding transformations. For each draft position $i\in\{1,\dots,\gamma\}$, let $q_i$ and $p_i$ denote the draft and target next-token distributions conditioned on the same active decoding context. If there exists $\varepsilon_{\mathrm{pos}}\ge0$ such that, whenever position $i$ is reached,
\begin{equation}
   \mathrm{KL}(q_i\|p_i)\le \varepsilon_{\mathrm{pos}}, 
\end{equation}
then the expected acceptance rate satisfies
\begin{equation}
    \frac{\mathbb{E}[A_\gamma]}{\gamma}
    \ge
    \max\left\{
    0,\,
    1 - \frac{\gamma + 1}{2}
    \sqrt{\frac{\varepsilon_{\mathrm{pos}}}{2}}
    \right\}. 
\end{equation}
\end{theorem}
\endgroup
\addtocounter{theorem}{-1}
The theorem shows that improving self-speculative decoding amounts to reducing the per-position divergence between the early-exit draft distribution and the full-depth target distribution. The proof is provided in~\cref{sec:appendix_proof} in the Appendix. In our setting, this means making
\begin{equation}
    q_i
    =
    p_E(\cdot\mid h_{\varphi}(\mathbf{v}),\mathbf{q},y_{<i})
    \quad\text{close to}\quad
    p_i
    =
    p_T(\cdot\mid h_{\varphi}(\mathbf{v}),\mathbf{q},y_{<i}).
\end{equation}
A direct draft-target matching loss is possible, but it is not ideal: both $p_E$ and $p_T$ are conditioned on pruned vision tokens, so the two branches may become mutually consistent while still drifting away from the original full-token model. To preserve the original model behavior, we introduce a frozen full-token teacher distribution $r_i=p^{*}(\cdot\mid \mathbf{v},\mathbf{q},y_{<i})$, where $p^{*}$ is the original language model with all vision tokens. By the triangle inequality of total variation,
\begin{equation}
    \mathrm{TV}(q_i,p_i)
    \le
    \mathrm{TV}(q_i,r_i)+\mathrm{TV}(p_i,r_i),
\end{equation}
and Pinsker's inequality further relates each term to a KL divergence to the teacher. Therefore, aligning both the early-exit branch and the full-depth pruned-token branch to the same full-token teacher indirectly reduces the draft-target gap in the theorem while preserving task behavior.
\begin{table*}[t]
    \centering
    \tablestyle{2.8pt}{1.2}
    \caption{\textbf{Results on video understanding tasks with Qwen2.5-VL-7B}. Results of other baselines are from FlashVID~\citep{flashvid} and we report accuracy for all benchmarks. The best result with the same retained tokens is highlighted in \textbf{bold}.}
    \vspace{-0.6em}
    \resizebox{\linewidth}{!}{
        \begin{tabular}{l c c c c c c c c c c}
            \toprule
            \multirow{2}{*}{\textbf{Method}} & \multicolumn{4}{c}{\textbf{VideoMME}} & \multicolumn{2}{c}{\textbf{EgoSchema}} & \multirow{2}{*}{\textbf{\makecell{LongVideo \\ Bench}}}& \multirow{2}{*}{\textbf{MVBench}} & \multicolumn{2}{c}{\textbf{Avg}.} \\
            \cmidrule(lr){2-5} \cmidrule(lr){6-7} \cmidrule(lr){10-11}
             & Short& Medium & Long & Overall & Subset & Total &  & & Acc. & Rel. Acc.(\%)\\
            \midrule
            \multicolumn{11}{c}{\cellcolor{mygray} \textit{100\% Tokens}} \\
            Qwen-2.5-VL-7B    & 72.6 & 61.4 & 49.9 & 61.3 & 60.2 & 58.3 & 58.9 & 68.0 & 61.6 & 100.0 \\
            \midrule

            \multicolumn{11}{c}{\cellcolor{mygray} \textit{Retain 25\% Tokens}} \\
            FastV      & 71.2 & 57.8 & 51.6 & 60.2 & 60.2 & 57.2 & 54.6 & 67.4 & 59.8 & 97.1 \\
            VisionZip  & 70.7 & 57.9 & 51.2 & 59.9 & 58.6 & 57.0 & 57.1 & 67.3 & 60.3 & 97.9 \\
            FastVID    & 71.2 & 57.8 & 49.9 & 59.6 & 58.2 & 56.7 & 58.0 & 65.5 & 60.0 & 97.4 \\
            FlashVID   & 71.1 & 58.7 & 49.1 & 59.6 & 59.4 & 57.2 & 58.1 & 67.1 & 60.5 & 98.2 \\
            \ours      & \textbf{71.8} & \textbf{60.7} & \textbf{52.0} & \textbf{61.5} & \textbf{60.6} & \textbf{58.2} & \textbf{58.3} & \textbf{68.0} & \textbf{61.5} & \textbf{99.8}\\

            \midrule
            \multicolumn{11}{c}{\cellcolor{mygray} \textit{Retain 20\% Tokens}} \\
            FastV      & 69.4 & 57.0 & 51.2 & 59.2 & \textbf{60.2} & 57.1 & 54.2 & 66.8 & 59.3 & 96.3 \\
            VisionZip  & 69.6 & 57.2 & 50.2 & 59.0 & 58.6 & 56.6 & 56.3 & 66.4 & 59.6 & 96.8 \\
            FastVID    & 69.9 & 56.3 & 49.7 & 58.6 & 57.2 & 56.4 & 57.8 & 64.7 & 59.4 & 96.4 \\
            FlashVID   & 70.4 & 58.6 & 49.7 & 59.6 & 59.2 & 56.8 & 58.1 & 66.5 & 60.2 & 97.7 \\
            \ours      & \textbf{71.6} & \textbf{59.4} & \textbf{51.8} & \textbf{60.9} & \textbf{60.2} & \textbf{57.6} & \textbf{58.1} & \textbf{67.2} & \textbf{61.0} & \textbf{98.9}\\

            \midrule
            \multicolumn{11}{c}{\cellcolor{mygray} \textit{Retain 15\% Tokens}} \\
            FastV      & 67.4 & 55.2 & 51.1 & 57.9 & 59.6 & 56.5 & 52.2 & 65.9 & 58.1 & 94.3 \\
            VisionZip  & 68.8 & 56.7 & 49.1 & 58.2 & 56.2 & 55.7 & 56.3 & 66.0 & 59.0 & 95.8 \\
            FastVID    & 68.2 & 56.9 & 49.4 & 58.2 & 56.6 & 56.0 & 56.8 & 63.6 & 58.6 & 95.1 \\
            FlashVID   & 69.8 & 57.1 & 49.3 & 58.7 & 57.6 & 56.4 & 56.8 & 66.6 & 59.6 & 96.8 \\
            \ours{}    & \textbf{70.4} & \textbf{57.8} & \textbf{51.3} & \textbf{59.8} & \textbf{60.0} & \textbf{57.0} & \textbf{57.6} & \textbf{67.2} & \textbf{60.4} & \textbf{98.0}\\

            \midrule
            \multicolumn{11}{c}{\cellcolor{mygray} \textit{Retain 10\% Tokens}} \\
            FastV      & 63.7 & 54.7 & 49.3 & 55.9 & 58.6 & 54.9 & 51.1 & 63.6 & 57.3 & 91.6 \\
            VisionZip  & 67.0 & 54.7 & 47.6 & 56.4 & 55.8 & 55.5 & 54.5 & 64.3 & 57.7 & 93.7 \\
            FastVID    & 66.3 & 53.6 & 49.0 & 56.3 & 56.0 & 55.6 & 55.4 & 62.3 & 57.4 & 93.2 \\
            FlashVID   & 68.1 & 54.7 & 49.0 & 57.3 & 57.4 & 55.9 & 57.1 & 65.5 & 58.9 & 95.6 \\
            \ours      & \textbf{68.9} & \textbf{55.0} & \textbf{49.8} & \textbf{57.9} & \textbf{59.2} & \textbf{56.0} & \textbf{58.0} & \textbf{65.8} & \textbf{59.4} & \textbf{96.4}\\

            \bottomrule
        \end{tabular}
    }
    \label{tab:exp_qwen2p5_7b_video}
\vspace{-1.5em}
\end{table*}
\vspace{-1em}
\paragraph{Stage 2: LoFT with on-policy teacher-bridge distillation.}
Motivated by the bound, LoFT jointly updates the pruner $h_{\varphi}$ and the language model $p_{\theta}$. For each image-query pair, the current student first generates an on-policy response with selected vision tokens $\mathbf{y}_s \sim p_{\theta}(\cdot\mid h_{\varphi}(\mathbf{v}),\mathbf{q})$. We then distill the student on its own generated prefixes, rather than on ground-truth prefixes, to reduce the mismatch between teacher-forced training and autoregressive inference. Along each prefix $y_{s,<\ell}$, the frozen teacher $p^{*}$ receives all vision tokens $\mathbf{v}$, while the student receives only selected vision tokens $h_{\varphi}(\mathbf{v})$. To train both the draft and target branches, LoFT randomly drops the last $T-E$ layers of the student with probability $\epsilon$. The student distribution used in the loss is
\begin{equation}
    p^{\prime}_{\theta}(\cdot \mid h_{\varphi}(\mathbf{v}), \mathbf{q}, y_{s,<\ell})
=
\begin{cases}
p_{E}(\cdot \mid h_{\varphi}(\mathbf{v}), \mathbf{q}, y_{s,<\ell}), & \text{with probability } \epsilon,\\
p_{T}(\cdot \mid h_{\varphi}(\mathbf{v}), \mathbf{q}, y_{s,<\ell}), & \text{with probability } 1-\epsilon.
\end{cases}
\end{equation}
The LoFT objective is
\begin{equation}
    \mathcal{L}_{\mathrm{LoFT}}(\theta,\varphi)
    =
    \sum_{\ell=1}^{|\mathbf{y}_s|}
    \mathrm{KL}
    \left(
    p^{\prime}_{\theta}
    (\cdot\mid h_{\varphi}(\mathbf{v}),\mathbf{q},y_{s,<\ell})
    \|
    p^{*}
    (\cdot\mid \mathbf{v},\mathbf{q},y_{s,<\ell})
    \right).
\end{equation}
When $p^{\prime}_{\theta}=p_E$, the loss directly trains the early-exit draft distribution that proposes speculative tokens. When $p^{\prime}_{\theta}=p_T$, the loss adapts the full-depth model to pruned vision tokens, preserving target quality after pruning. Since both branches are aligned to the same full-token teacher on the same on-policy prefixes, LoFT optimizes the distributional condition suggested by Theorem~\ref{thm:accept_rate} while also adapting \oursToken{} to the language model under pruned vision inputs.

During training, to train \oursToken{}, we use a straight-through estimator~\citep{BengioLC13STE} and directly copy gradients from the language model $p_{\theta}$. We find that this simple strategy already works well for the initial experiments in this work. Specifically, we denote the hard selection mask $m_i^{\textrm{hard}}=\mathbb{I}[i\in \mathcal{I}_k]$ and $m=m_i^{\textrm{hard}}+\mathbf{s}-\textrm{sg}(\mathbf{s})$, where $\textrm{sg}$ denotes the stop-gradient operation. During the forward pass, $m$ is equivalent to $m^{\textrm{hard}}$, preserving the hard Top-$k$ selection behavior. During the backward pass, the surrogate gradient allows gradients to be propagated to the token importance predictor $h_{\varphi}$ through the discrete selection step.

\section{Experiments}
\label{sec:exp}
\subsection{Settings}
\paragraph{Benchmarks and metrics.}
We evaluate our method on multiple image and video understanding tasks. For image understanding, we choose GQA~\citep{gqa}, MMBench~\citep{mmbench}, MME~\citep{mme}, POPE~\citep{pope}, ScienceQA~\citep{scienceqa}, VQA\textsuperscript{Text}~\citep{textvqa}, and OCRBench~\citep{ocrbench}. As for video understanding, we adopt four widely used video understanding benchmarks, including VideoMME~\citep{video_mme}, EgoSchema~\citep{egoschema}, LongVideoBench~\citep{longvideobench}, and MVBench~\citep{mvbench}. See~\cref{sec:appendix_benchmarks} for more details. We report performance under different token retention ratios and relative accuracy (Rel. Acc.) compared with full tokens to assess the relative performance degradation under token pruning. 

\paragraph{Models.}
We mainly evaluate our method on Qwen2.5-VL-7B~\citep{qwen2p5-vl} in the main text. For image understanding tasks, we include LLaVA-1.5-7B~\citep{llava1p5} as an additional comparison following previous work. For video understanding tasks, we also add LLaVAOneVision~\cite{li2025llavaonevision} and LLaVA-Video~\citep{zhang2025llavavideo}. See~\cref{sec:appendix_results} in the Appendix for more results. The above models share a typical ``ViT-Projector-LM'' architecture. We further discuss extensions to the Qwen3-VL~\citep{qwen3-vl} series with DeepStack~\citep{meng2024deepstack} and Qwen3.5-family\footnote{\url{https://huggingface.co/collections/Qwen/qwen35}} models in~\cref{sec:appendix_qwen3/3p5} in the Appendix.

\paragraph{Implementation details.}
We set pooling size $b=32$ (c.f.~\cref{eq:global_attn}) and window size $w=16$ (c.f.~\cref{eq:local_attn}) in \oursToken. And set the number of exit layers $E$ to 25\% of the number of language model layers, e.g., $E=7$ for Qwen2.5-VL-7B. During inference, we set the number of draft tokens to $\gamma=6$. During evaluation, we keep the same settings as baselines, such as the base model, number of retained tokens, and evaluation protocol, and report official results for fair comparison. See more evaluation details in~\cref{sec:appendix_eval_details} and training details in~\cref{sec:appendix_training_details}.

\begin{figure*}[t]
\centering
\begin{minipage}[t]{0.52\textwidth}
    \vspace{0pt}
    \centering
    \resizebox{\linewidth}{!}{
    \begin{tabular}{ccc|cc|c}
        \toprule
         &  &  & \textbf{MVBench} & \textbf{EgoSchema} & \textbf{POPE} \\ 
         Global& Local & Cross& Acc. & Acc. & F1 \\
        \midrule
         \yes &  &  & 64.8 & 58.8 & 71.45 \\
           & \yes &  & 65.2 & 57.6 & 73.84 \\
           &  & \yes & 65.6 & 57.4 & 65.32 \\
          \yes & \yes & \yes & 65.8 & 59.2 & 74.63 \\
        \multicolumn{3}{c|}{\textcolor{lightgray}{All tokens}} & 
        \textcolor{lightgray}{68.0} &  
        \textcolor{lightgray}{60.2} & 
        \textcolor{lightgray}{86.16} \\
        \bottomrule    
    \end{tabular}
    }
    \captionof{table}{\textbf{Ablation on the design of \oursToken}. We present results with \textcolor{lightgray}{all tokens} as a reference. Experimental results on image (POPE) and video benchmarks (MVbench and EgoSchema) demonstrate that our model maintains robust performance even under extreme token compression, effectively retaining only 5\% and 10\% of tokens, respectively.}
    \label{tab:ablation_tokenselection}
\end{minipage}
\hfill
\begin{minipage}[t]{0.44\textwidth}
    \vspace{0pt}
    \centering
    \includegraphics[width=\linewidth]{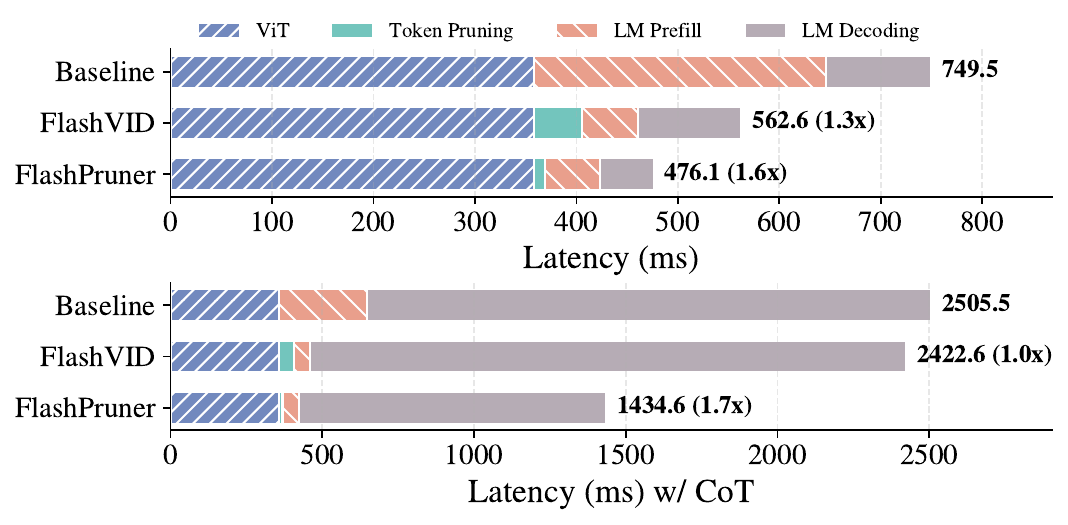}
    \caption{\textbf{Latency breakdown} for baseline (no token pruning), FlashVID and \oursToken{} on MVBench under 10\% vision tokens retained. Detailed numbers are included in~\cref{tab:latency_stat}.}
    \label{fig:latency}
\end{minipage}
\vspace{-1em}
\end{figure*}
\subsection{Main Results}
\paragraph{Results on image understanding benchmarks.}
\cref{tab:exp_qwen2p5_7b_image} shows that \ours{} consistently outperforms prior token reduction methods across all evaluated image understanding benchmarks with different token retention budgets. When retaining 20\% of vision tokens, \ours{} achieves an average relative accuracy of 98.7\%, substantially closing the gap to the full-token baseline and surpassing VisionZip, DivPrune, and MMTok by clear margins. Notably, \ours{} not only maintains performance on standard VQA-style datasets such as GQA and VQA\textsuperscript{Text}, but also produces fewer object hallucinations compared to other token pruning approaches, as shown by results on POPE benchmark for hallucination evaluation.

As the token budget becomes more constrained, the advantage of \ours{} becomes increasingly pronounced. Under the 10\% setting, \ours{} maintains 93.5\% relative accuracy, outperforming the closest competitor (MMTok) by 5.0 points, while achieving better performance across all individual datasets. This trend continues in the extreme 5\% regime, where \ours{} still retains 82.2\% of the full performance, significantly higher than MMTok (79.0\%) and other baselines. Overall, these results demonstrate that \ours{} maintains strong image understanding capabilities even with highly compressed vision tokens.
\paragraph{Results on video understanding benchmarks.}
\cref{tab:exp_qwen2p5_7b_video} shows that \ours{} consistently outperforms existing token reduction methods across diverse video understanding benchmarks under different token retention ratios. When retaining 25\% of tokens, \ours{} achieves an average relative accuracy of 99.8\%, nearly matching the full-token baseline, and surpassing all prior methods. As the token budget decreases, \ours{} continues to demonstrate superior performance. Under the 20\% setting, \ours{} achieves 98.9\% relative accuracy, outperforming FlashVID, the strongest baseline, by a clear margin. This advantage remains consistent at 15\% and 10\% budgets, where \ours{} achieves 98.0\% and 96.4\% relative accuracy, respectively. Compared to other methods, \ours{} exhibits more stable performance degradation as token budgets shrink, especially on challenging long video benchmarks such as VideoMME (Long) and LongVideoBench, suggesting that \oursToken{} effectively compresses long vision sequences. Results demonstrate that \ours{} also works in the video understanding scenario, especially for long videos.
\subsection{Analysis}
\paragraph{Design of \oursToken.} \cref{tab:ablation_tokenselection} shows the effect of different components in \oursToken. We find that the individual components generally contribute to performance improvements across all three tasks. However, the relative importance of each component varies across different tasks. We speculate that each task may possess an inherent bias regarding which pattern matters. Combining all modules consistently achieves the best performance across different tasks.
\begin{figure}[t]
    \centering
    \begin{minipage}{0.45\textwidth}
        \centering
        \textit{\tiny What is the color of this object? \\ A. red B. blue C. yellow D. green} \\[0.2cm]
        \includegraphics[width=\textwidth]{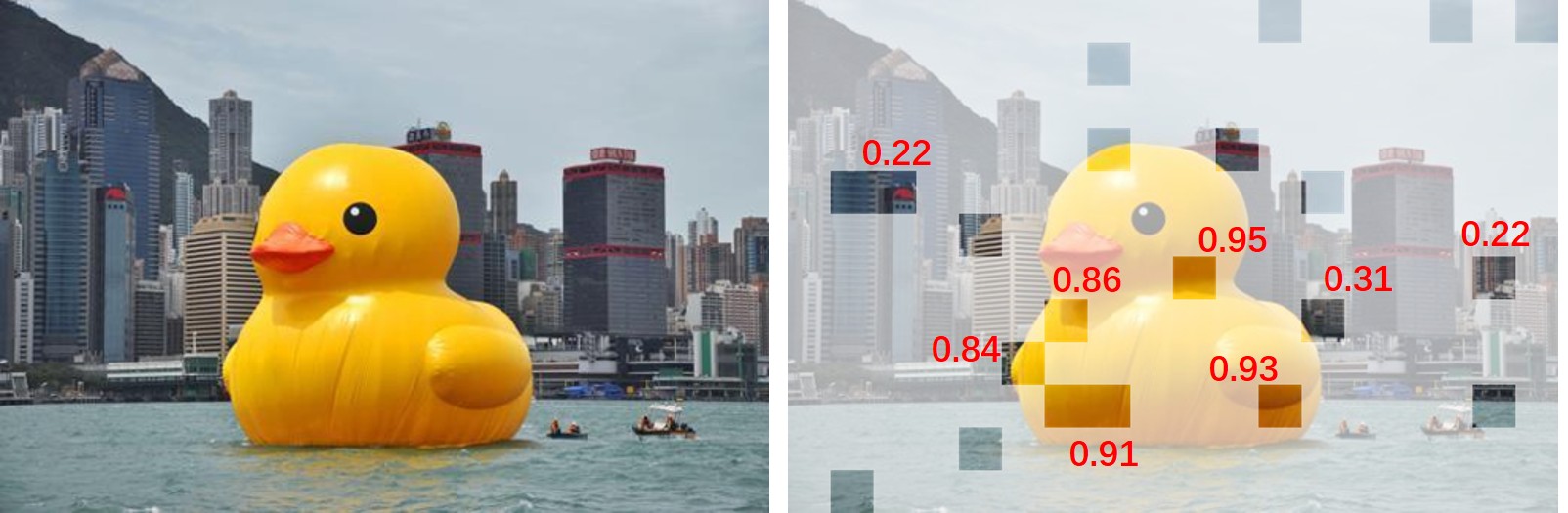}
    \end{minipage}%
    \hspace{0.5cm}
    \begin{minipage}{0.45\textwidth}
        \centering
         \textit{\tiny Which is right? \\ A. The orange is next to the apple B. The apple is on the left \\ C. The orange is on the right D. All above are not right}
        \includegraphics[width=\textwidth]{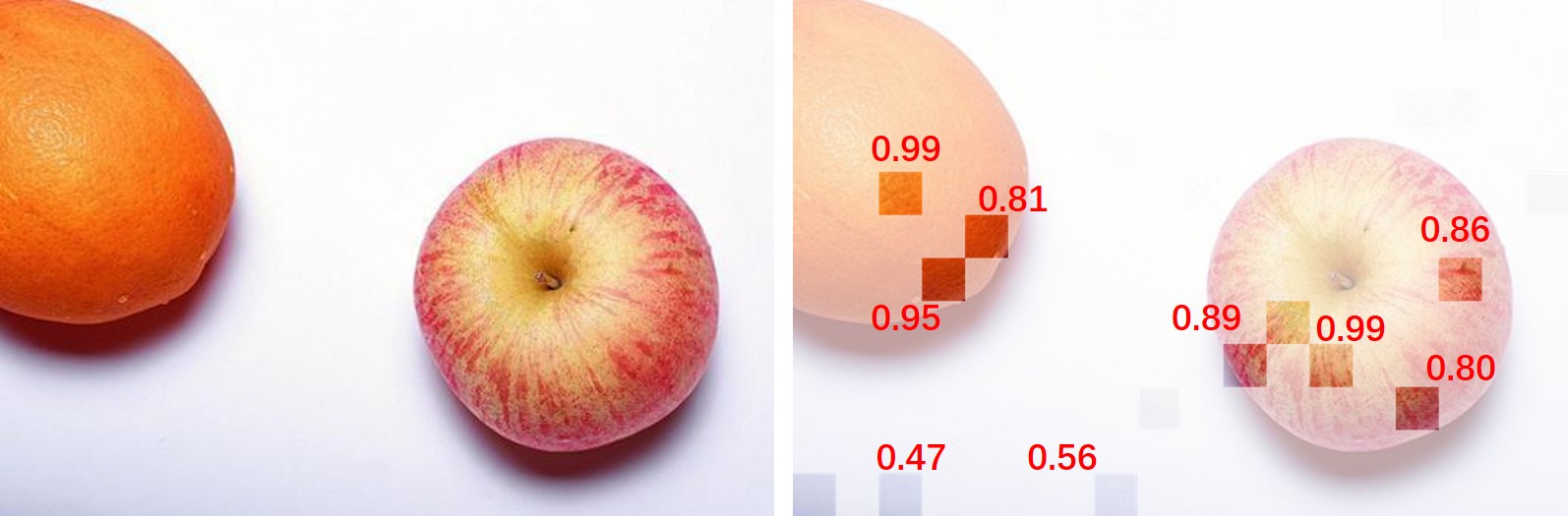}
    \end{minipage}
\vspace{-.5em}
\caption{\textbf{Visualization of selected tokens}. We highlight importance score (sigmoid with $\mathbf{s}$) with \textcolor{red}{red} and make the unselected tokens slightly transparent for clarity.}
\label{fig:visualize_select_token}
\vspace{-1.5em}
\end{figure}

\paragraph{Latency analysis.}
Next, we analyze the efficiency of the proposed method. We report latency on a single NVIDIA RTX5090 GPU. Results shown in~\cref{fig:latency} show the time cost of different baselines on MVBench~\citep{mvbench} with only 10\% of vision tokens retained. We observe that our \ours{} shows high efficiency for token selection compared with FlashVID due to our design being compatible with efficient attention implementations. By reducing the number of vision tokens, the time-to-first-token is largely reduced by 1.53$\times$ (646.5 ms \textit{vs.} 423.6 ms). In the decoding phase, \ours{} accelerates decoding by 1.96$\times$ compared with the baseline and generates 116.7 tokens per second. The total latency of prefill and decoding is reduced by 1.6$\times$ compared with the baseline. Furthermore, our \ours{} achieves high speedup in the decoding stage, which substantially reduces the decoding time. This advantage will be amplified when using CoT prompts because CoT increases decoding length greatly, as shown in~\cref{fig:latency}. \ours{} achieves 1.7$\times$ speedup while FlashVID has almost no speedup, which shows the importance of acceleration in the decoding stage.

\paragraph{Visualization.}
We visualize selected tokens in~\cref{fig:visualize_select_token}, showing that \oursToken{} selects question-relevant vision tokens while preserving visual information.

\section{Conclusion}
In this paper, we present \ours, an efficient and effective approach for accelerating inference of VLMs. \oursToken{} selects the most important vision tokens effectively and accelerates the prefill stage. In addition, we propose LoFT to make self-speculative decoding with early layers accessible during the decoding stage to accelerate decoding. Extensive ablation and comparative experiments show that \ours{} achieves high performance in terms of accuracy and speedup.

\begin{ack}
We thank the anonymous reviewers for their valuable comments and suggestions. This work was supported by the  Yangcheng Scholars Research Project (No.2024312049) and Guangdong Provincial Key Lab of Integrated Communication, Sensing and Computation for Ubiquitous Internet of Things(No.2023B1212010007). 
The authors declare no competing interests.
\end{ack}

\bibliographystyle{plain}
\bibliography{ref}

\clearpage
\appendix
\section{Related Work}
\label{sec:related_work}
\paragraph{Vision-language models.}
The development of large language models~\citep{gpt3,rao2026fragfusebypassingaccesscontrol,qwen3,twobirds,jiang2025sosbench,wang2024weaverfoundationmodelscreative} and their agents~\citep{ma-etal-2026-intragent,zhou2023agentsopensourceframeworkautonomous,OU2025314} has reshaped the landscape of artificial intelligence. Meanwhile, VLMs have been growing based on powerful language models to perform visual understanding and reasoning. VLMs integrate a vision encoder (e.g., ViT~\citep{vit,yang2024scaling}), a projection module, and a language model~\citep{gpt3} to perform multimodal tasks~\citep{qwen2p5-vl,wang2026athena,wang2025last,wang2026self,internvl3p5,zhang2026evaluating,zhang2026mitigating,zhang2026instruction}. Modern VLMs can handle high-resolution images~\citep{qwen2p5-vl} and long videos~\citep{zhang2025llavavideo}. However, high-resolution images and long videos are encoded into multiple vision tokens by ViT, which introduces high complexity, especially for the attention module, and increases the prefill latency. In addition, for complex problems such as visual reasoning, VLMs usually generate multiple text tokens in the decoding phase to perform chain-of-thought reasoning~\citep{qwen3-vl,cot}, which introduces high latency in the decoding stage.

\paragraph{Inference acceleration of VLMs.}
Previous methods for inference acceleration of VLMs mainly focus on token reduction utilizing visual token redundancy. FastV~\citep{fastv} first studies the redundancy among vision tokens and shows that pruning vision tokens after the vision encoder could accelerate inference of VLMs while maintaining the performance. Following it, many approaches are proposed to reduce the number of vision tokens using vision redundancy~\citep{fastv,visionzip,zhang2025beyond}, vision diversity-based criterion~\citep{alvar2025divprune,dong2026mmtok}, text-to-vision relevance~\citep{sparsevlm}, trainable token selection modules~\citep{shao2025growing}, and consistency distillation~\citep{internvl3p5,wen2026efficient}. Many approaches usually use attention maps~\citep{fastv,flashvid,shao2025growing,visionzip,xu2025hivtptrainingfreemethodimprove} as signals. This leads to two limitations: a) it is not compatible with FlashAttention~\citep{dao2022flashattention} and leads to less inference speedup compared with theoretical gains and b) attention maps also suffer from internal bias in retaining tokens at the end of visual sequences according to~\citep{chen2025variation}. In addition, although reducing vision tokens effectively accelerates the prefill stage of the language model part of VLMs, their speedup in the decoding stage is limited. To tackle the above limitations, we present \ours, a lightweight vision token pruning block to accelerate the prefill stage and propose LoFT to adopt \oursToken{} and self-speculative decoding to accelerate decoding during inference.

\section{Evaluation Benchmarks}
\label{sec:appendix_benchmarks}
In this section, we provide a brief overview of all benchmarks used in our experiments, including image and video tasks.
\subsection{Image Benchmarks}
Evaluation on image benchmarks in total involves 10 benchmarks as we present below where 7 benchmarks are used in the main text and 3 additional benchmarks are used in the appendix.

\textbf{GQA}~\citep{gqa} focuses on visual understanding and reasoning with spatial relationships and object properties. It evaluates VLMs' ability to perform visual reasoning under visual environments. For GQA, accuracy over all questions is reported.

\textbf{MMBench}~\citep{mmbench} contains over 3000 multiple-choice questions spanning 20 ability dimensions to conduct object evaluation for VLMs. We report accuracy for validation set of MMBench with 4329 questions.

\textbf{MME}~\citep{mme} evaluates VLMs in terms of perception and cognition abilities on a total of 14 sub-tasks. We report the summation of perception and cognition scores (P+C in~\cref{tab:exp_qwen2p5_7b_image,tab:exp_llava1p5_7b_image}).

\textbf{POPE}~\citep{pope} evaluates object hallucination by asking binary questions about objects in the image. We report F1 score following previous work~\citep{dong2026mmtok}.

\textbf{VQA}\textsuperscript{Text}~\citep{textvqa} evaluates a model's ability to analyze and reason about text in images. We report accuracy on the validation set with 5000 questions.

\textbf{ScienceQA}~\citep{scienceqa} (SQA) is a benchmark including 21K multimodal multiple-choice questions about natural, language, and social science topics. It evaluates VLMs' capability of multimodal comprehension, multi-step reasoning, and interpretability. We test on the test set for questions with images as input, which contains 2017 questions.

\textbf{OCRBench}~\citep{ocrbench} is designed to evaluate the optical character recognition capabilities of VLMs across 29 sub-tasks with five major categories---text recognition, scene text-centric VQA, document-oriented VQA, key information extraction, and handwritten mathematical expression recognition. We report accuracy on 1000 questions.

\textbf{VQA-V2}~\citep{vqa_v2} provides a large-scale evaluation of VLMs about understanding of vision, language and commonsense knowledge. We report accuracy on the validation set with 214354 questions.

\textbf{MMMU}~\citep{mmmu} is designed to test the ability of VLMs on massive multi-discipline tasks that require college-level subject knowledge and deliberate reasoning. We report accuracy on the validation set containing 900 questions.

\textbf{SEED}~\citep{li2023seed} consists of 19K multiple-choice questions with 12 evaluation domains. We report accuracy on 18K questions with images input.
\subsection{Video Benchmarks}
We evaluate our method using four benchmarks: VideoMME~\citep{video_mme}, EgoSchema~\citep{egoschema}, LongVideoBench~\citep{longvideobench} and MVBench~\citep{mvbench}.

\textbf{VideoMME}~\citep{video_mme} includes 900 videos from six domains with 30 subfields. The duration of videos ranges from 11 seconds to one hour. It contains 2700 multiple-choice questions. We report the accuracy of all questions.

\textbf{EgoSchema}~\citep{egoschema} has 5031 five-way choice questions and all videos are three minutes long. We report accuracy for the subset of 500 questions and the total 5031 questions.

\textbf{LongVideoBench}~\citep{longvideobench} is designed to evaluate the ability of VLMs to understand long videos. It includes 1337 questions from 752 videos for the validation set and 5341 questions from 3011 videos for the test set. We report results on the validation set.

\textbf{MVBench}~\citep{mvbench} has 4000 questions from 20 task types. We report accuracy on all questions.

\section{Training Details}
\label{sec:appendix_training_details}
\paragraph{Training data.}
For Qwen2.5-VL-7B, since its post-training data is not publicly accessible, we use a subset from FineVision~\citep{wiedmann2025finevision}. We randomly sample approximately 1M samples for Stage 1 and 6K samples for Stage 2. To support efficient inference for videos, we also randomly sample a portion of LLaVA-Video-178K~\cite{zhang2025llavavideo} in two stages, with 100K samples for Stage 1 and 1K for Stage 2.

For experiments with LLaVA series models, we use the corresponding post-training dataset for each model.

\paragraph{Training data and details.}
We summarize training hyperparameters in~\cref{tab:training_hyperparameters}.

\section{Evaluation Details}
\label{sec:appendix_eval_details}
For Qwen2.5-VL-7B, we set the minimum and maximum number of pixels per image to $256 \times 28\times 28$ and $2048 \times 28 \times 28$ on image benchmarks following~\citep{dong2026mmtok}, respectively. For video benchmarks, we sample 32 frames following~\citep{flashvid}. We use greedy decoding for stable and reproducible evaluation and follow settings in \texttt{lmms-eval}.\footnote{\url{https://github.com/evolvinglmms-lab/lmms-eval}}

\section{More Experimental Results and Analysis}
\label{sec:appendix_results}
\subsection{More Evaluation on Other Models}
We validate our method with other series models to show the generalization of the proposed method.
\paragraph{Results on LLaVA-1.5-7B.}
We compare our method with previous works on LLaVA-1.5-7B~\citep{llava1p5}, a popular model used in previous work. For benchmarks, we add VQA-v2~\citep{vqa_v2}, MMMU~\citep{mmmu}, SEED~\citep{li2023seed} following~\citep{dong2026mmtok}. We add two additional baselines: TwigVLM~\citep{shao2025growing}, a training-based approach, and SparseVLM~\citep{sparsevlm}.

We list results in~\cref{tab:exp_llava1p5_7b_image}. Different from Qwen2.5-VL-7B, LLaVA-1.5-7B has a fixed number of vision tokens for
arbitrary visual inputs, i.e., 576 tokens for every image. \ours{} achieves the best performance under different retained token rates. Specifically, \ours{} gets 100.1\%, 99.6\%, and 98.3\% with 192/128/64 vision tokens.

\paragraph{Results on LLaVAOneVision and LLaVA-Video.}
To extend evaluation to video understanding tasks, we further evaluate \ours{} with LLaVAOneVision(-7B) and LLaVA-Video(-7B). We add PruneVID~\citep{prunevid} following~\citep{flashvid}. We sample 32 and 64 frames for LLaVAOneVision and LLaVA-Video, respectively.

Results are shown in~\cref{tab:exp_llavaov_7b_video} and~\cref{tab:exp_llavavideo_7b_video}. Notably, \ours{} consistently outperforms previous state-of-the-art methods by a large margin across different retained token ratios and benchmarks.

\subsection{More Ablation Study}
\begin{figure}[t] 
\centering 
\includegraphics[width=0.8\linewidth]{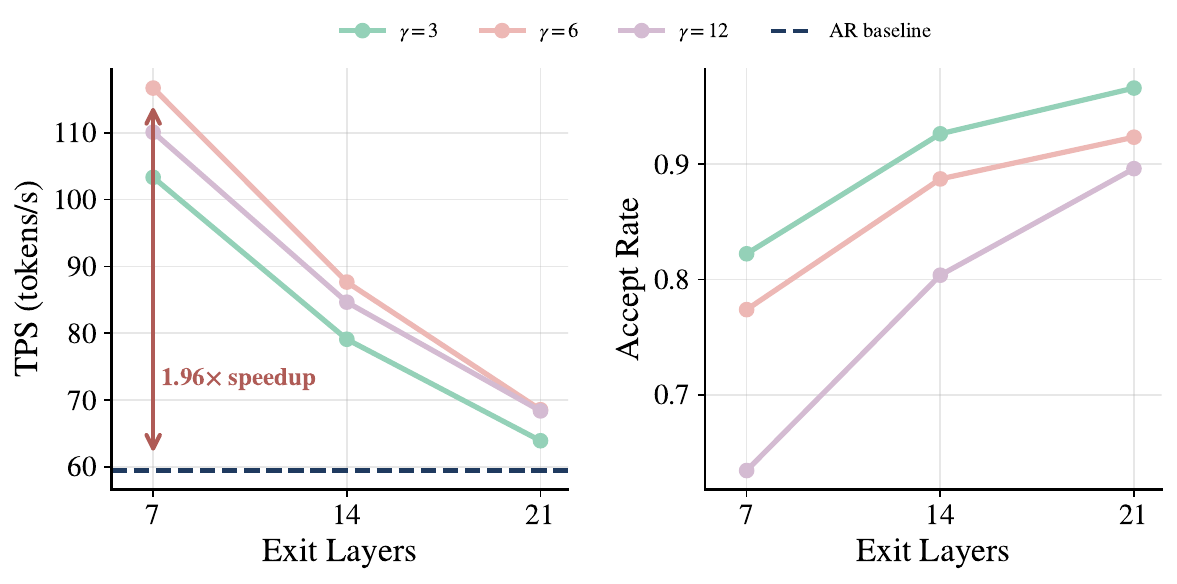} 
\caption{\textbf{Ablation study} on $\gamma$ and $E$ for self-speculative decoding.} 
\label{fig:ablation_ssd} 
\end{figure}

\paragraph{Hyperparameters for self-speculative decoding.}
We first study the effect of different hyperparameters for self-speculative decoding, i.e., the number of draft tokens $\gamma$ and the exit layer $E$. \cref{fig:ablation_ssd} shows the number of generated tokens per second under different settings in the decoding stage. We find that decoding speed generally improves across different exit layers and draft token counts compared to the autoregressive baseline. For a given number of draft tokens, decoding speed increases as $E$ decreases. We observe that $\gamma=6$ achieves the highest speedup ($\sim 1.96\times$). We also study the acceptance rate of draft tokens, as shown in~\cref{fig:ablation_ssd}. \cref{fig:ablation_ssd} indicates that an excessively large $\gamma$ generates too many tokens that fail verification, which wastes the draft model's computation and ultimately reduces the overall speedup.

\paragraph{Latency breakdown.}
We present detailed statistics of~\cref{fig:latency} in~\cref{tab:latency_stat}.

\begin{figure}[t] 
\centering 
\includegraphics[width=0.6\linewidth]{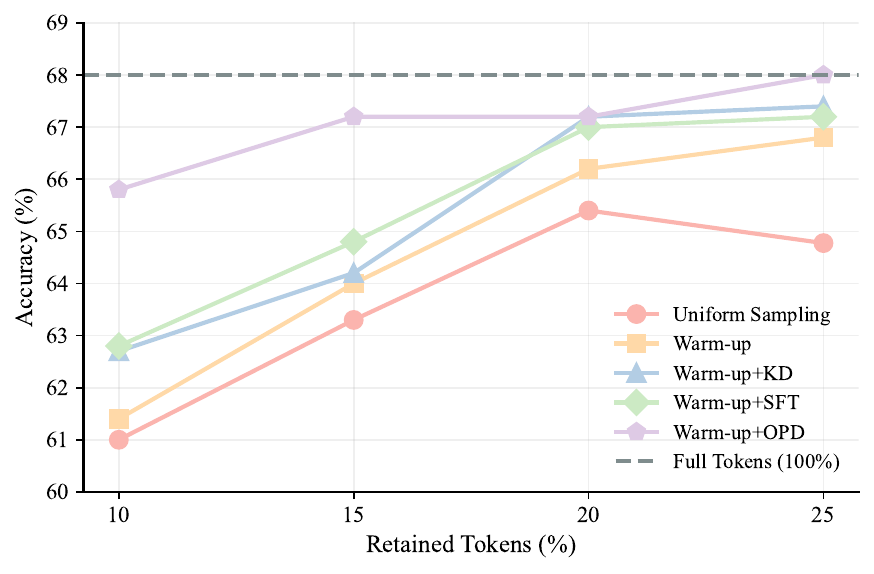} 
\caption{\textbf{Comparison on different training methods.} Uniform sampling denotes we directly uniform sample tokens at inference without any adaptation and training. We report results on MVBench with Qwen2.5-VL-7B.} 
\label{fig:ablation_training} 
\end{figure}

\paragraph{Ablation on training methods.} 
We compare different training strategies in~\cref{fig:ablation_training}. We observe that the warm-up stage improves uniform sampling at all ratios of retained tokens, which shows the effectiveness of \oursToken. After the warm-up stage, we try three different strategies in the second stage: SFT, off-policy KD and on-policy distillation. Off-policy KD and SFT achieve comparable performance, while on-policy distillation outperforms them clearly, especially in lower token-retention ratios, e.g., 10\% and 15\% retained tokens.

\subsection{Efficiency Analysis.}
\label{sec:appendix_results_efficiency}
\paragraph{Efficiency analysis of \oursToken.}
\oursToken{} introduces additional parameters $9d^2+3d+3$. For example, for Qwen2.5-VL-7B~\citep{qwen2p5-vl}, $d=5120$ and \oursToken{} has 236M parameters, which contains only 3\% of the total parameters of Qwen2.5-VL-7B. Moreover, \oursToken{} is highly efficient with FlashAttention because we only need the final output and do not need the attention map.

In addition, when we select vision tokens based on the score $\mathbf{s}$, we only need the set of selected tokens and do not need to sort them. In practice, for long sequences, we use:
\[
\texttt{flashinfer.top\_k(s, k, sorted=False)}
\]
and for short sequences, we use:
\[
\texttt{torch.topk(s, k, sorted=False)}
\]
to get the index set $\mathcal{I}_{K}$ efficiently\footnote{\url{https://docs.flashinfer.ai/api/topk.html}}.

\paragraph{Additional cache analysis in self-speculative decoding.}
To improve efficiency in self-speculative decoding, we save the query vectors in the $E$-th layer. Here we analyze the additional cache compared with standard KV size in autoregressive models. Consider a model with group query attention with $g$ KV heads, $h$ heads, $T$ layers, current token length $N$, hidden dimension $d$, we have dimension per head $d_h=d/h$. The total KV cache is $2TNd_hg$, and the additional Q cache is $hd_h$, so the additional cache ratio is $\dfrac{hd_h}{2TNd_hg}=\dfrac{h}{2TNg}$. For Qwen2.5-VL-7B, $h=28$, $g=4$, $T=28$, so the ratio is $\dfrac{1}{8N}$. For most situations, $N>100$ only requires $<0.125\%$ additional cache, which is negligible.

\section{Proof of Theorem 1}
\label{sec:appendix_proof}
In this section, we restate Theorem~\ref{thm:accept_rate} as the more detailed Theorem~\ref{thm:main} and prove it.

Let $\Vocab$ be a finite next-token vocabulary, let $\DeltaV$ be the probability simplex over $\Vocab$, and let all logarithms be natural. For $u,v\in\DeltaV$, write $u\ll v$ when $v(x)=0$ implies $u(x)=0$. Define
\begin{equation}
  \KL(u\|v)
  \coloneqq
  \begin{cases}
  \sum_{x:u(x)>0}u(x)\log\dfrac{u(x)}{v(x)}, & u\ll v,\\
  +\infty, & \text{otherwise},
  \end{cases}
  \label{eq:kl_def}
\end{equation}
and
\begin{equation}
  \TV(u,v)
  \coloneqq
  \frac{1}{2}\sum_{x\in\Vocab}|u(x)-v(x)|.
  \label{eq:tv_def}
\end{equation}
The distributions below are the post-processing distributions used by the sampler. Whenever $q_c,p_c\in\DeltaV$ are a draft/target pair, for $x$ with $q_c(x)>0$, define
\begin{equation}
  a_c(x)=\min\left\{1,\frac{p_c(x)}{q_c(x)}\right\}.
  \label{eq:accept_rule_global}
\end{equation}
The value of $a_c(x)$ on $\{x:q_c(x)=0\}$ is arbitrary. Define
\begin{equation}
  \alpha(c)=\E_{X\sim q_c}[a_c(X)],
  \qquad
  \bar{\alpha}_{\rho}=\E_{c\sim\rho}\alpha(c).
  \label{eq:global_acceptance_notation}
\end{equation}
Assume all context-indexed probability kernels appearing below are measurable. The bounds concern stochastic speculative acceptance, not wall-clock speedup or the output law of a full sampler. The rollout-to-inference transfer conditions are assumptions, not consequences of the LoFT objective alone.

\begin{theorem}[Conditional LoFT-transfer-to-acceptance bound]
\label{thm:main}
Let $\mathcal{C}$ be a measurable paired-context space. For each
$c=(s,\pi(s))\in\mathcal{C}$ with a shared generated prefix, let
$r_c=r(\cdot\mid s)$ be the full-token teacher distribution,
$q_c=q(\cdot\mid\pi(s))$ the early-exit draft distribution, and
$p_c=p(\cdot\mid\pi(s))$ the full-depth target distribution, all in
$\DeltaV$. Let $\nu$ be the inference-time paired-context distribution. If,
for finite $\varepsilon_E,\varepsilon_T\ge0$,
\begin{equation}
  \E_{\nu}\KL(q_c\|r_c)\le\varepsilon_E,\qquad
  \E_{\nu}\KL(p_c\|r_c)\le\varepsilon_T,
  \label{eq:main_branchwise}
\end{equation}
then
\begin{equation}
  \bar{\alpha}_{\nu}
  \ge
  1-\sqrt{\frac{\varepsilon_E}{2}}
   -\sqrt{\frac{\varepsilon_T}{2}}.
  \label{eq:main_branch_acceptance}
\end{equation}
If, for a LoFT rollout distribution $\mu$ on $\mathcal{C}$,
\begin{equation}
  \mathcal{L}_E=\E_{\mu}\KL(q_c\|r_c),\quad
  \mathcal{L}_T=\E_{\mu}\KL(p_c\|r_c),\quad
  \Lloft=\lambda\mathcal{L}_E+(1-\lambda)\mathcal{L}_T\le\varepsilon,
  \label{eq:main_loft_loss}
\end{equation}
with $\lambda\in(0,1)$, $0\le\varepsilon<\infty$, and
$\beta_E,\beta_T,\xi_E,\xi_T\ge0$, and
\begin{equation}
  \E_{\nu}\KL(q_c\|r_c)\le\beta_E\mathcal{L}_E+\xi_E,\qquad
  \E_{\nu}\KL(p_c\|r_c)\le\beta_T\mathcal{L}_T+\xi_T,
  \label{eq:main_transfer}
\end{equation}
then
\begin{equation}
  \bar{\alpha}_{\nu}
  \ge
  1
  -\sqrt{\frac{\beta_E\varepsilon/\lambda+\xi_E}{2}}
  -\sqrt{\frac{\beta_T\varepsilon/(1-\lambda)+\xi_T}{2}}.
  \label{eq:main_mixed_acceptance}
\end{equation}
Finally, for a block of $\gamma\in\mathbb{N}_+$ draft tokens, let $A_\gamma$
be the accepted prefix length. Suppose there is a filtration
$\{\mathcal{F}_i\}_{i=0}^{\gamma}$. For every $i=1,\ldots,\gamma$, suppose
$\{A_\gamma\ge i-1\}\in\mathcal{F}_{i-1}$, $C_i$ and $X_i$ are globally
defined random variables, and on the active event $\{A_\gamma\ge i-1\}$,
$C_i$ is $\mathcal{F}_{i-1}$-measurable and
$X_i\mid\mathcal{F}_{i-1}\sim q_{C_i}$; on the complementary stopped event
they are arbitrary. Assume also that, for every $i=1,\ldots,\gamma$,
\begin{equation}
  \E\!\left[
  \mathbf{1}_{\{A_\gamma\ge i\}}
  \mid \sigma(\mathcal{F}_{i-1},X_i)
  \right]
  =
  \mathbf{1}_{\{A_\gamma\ge i-1\}}a_{C_i}(X_i).
  \label{eq:main_block_process}
\end{equation}
If, for some finite $\varepsilon_{\mathrm{pos}}\ge0$,
\begin{equation}
  \KL(q_{C_i}\|p_{C_i})\le\varepsilon_{\mathrm{pos}}
  \quad\text{a.s.\ on }\{A_\gamma\ge i-1\},
  \qquad i=1,\ldots,\gamma,
  \label{eq:main_positionwise}
\end{equation}
then with
$\alpha_{\mathrm{pos}}=1-\sqrt{\varepsilon_{\mathrm{pos}}/2}$, if
$0\le\alpha_{\mathrm{pos}}\le1$,
\begin{equation}
  \E[A_\gamma]\ge\sum_{i=1}^{\gamma}\alpha_{\mathrm{pos}}^i.
  \label{eq:main_block_sum_bound}
\end{equation}
If $0\le\alpha_{\mathrm{pos}}<1$, then
\begin{equation}
  \E[A_\gamma]
  \ge
  \frac{\alpha_{\mathrm{pos}}(1-\alpha_{\mathrm{pos}}^\gamma)}
       {1-\alpha_{\mathrm{pos}}}.
  \label{eq:main_block_geometric_bound}
\end{equation}
Moreover, for all $\varepsilon_{\mathrm{pos}}\ge0$,
\begin{equation}
  \frac{\E[A_\gamma]}{\gamma}
  \ge
  \max\left\{
  0,\,
  1-\frac{\gamma+1}{2}\sqrt{\frac{\varepsilon_{\mathrm{pos}}}{2}}
  \right\}.
  \label{eq:main_block_bound}
\end{equation}
\end{theorem}

To prove our theorem, we first make the following assumptions.
\begin{assumption}[Post-processed stochastic speculative rule]
\label{assump:spec_rule}
For any context $c$, $q_c,p_c\in\DeltaV$ are the distributions after all
decoding transforms. For $x$ with $q_c(x)>0$,
\begin{equation}
  a_c(x)=\min\left\{1,\frac{p_c(x)}{q_c(x)}\right\}.
  \label{eq:accept_rule}
\end{equation}
The value of $a_c(x)$ on $\{x:q_c(x)=0\}$ is arbitrary.
\end{assumption}

\begin{assumption}[Paired teacher-bridge context]
\label{assump:paired_context}
There is a pruning map $\pi:\mathcal{S}\to\mathcal{S}_{\mathrm{pr}}$. Each
paired state is $c=(s,\pi(s))$ with a shared generated prefix. The distributions
$r_c=r(\cdot\mid s)$, $q_c=q(\cdot\mid\pi(s))$, and
$p_c=p(\cdot\mid\pi(s))$ belong to $\DeltaV$.
\end{assumption}

\begin{assumption}[Mixed LoFT transfer]
\label{assump:mixed_transfer}
The rollout distribution $\mu$ and inference distribution $\nu$ are defined on
the same paired-context space. For $\lambda\in(0,1)$,
\begin{equation}
  \mathcal{L}_E=\E_{\mu}\KL(q_c\|r_c),\qquad
  \mathcal{L}_T=\E_{\mu}\KL(p_c\|r_c),\qquad
  \Lloft=\lambda\mathcal{L}_E+(1-\lambda)\mathcal{L}_T.
  \label{eq:mixed_transfer_loss}
\end{equation}
There exist constants $\beta_E,\beta_T,\xi_E,\xi_T\ge0$ such that
\begin{equation}
  \E_{\nu}\KL(q_c\|r_c)\le\beta_E\mathcal{L}_E+\xi_E,\qquad
  \E_{\nu}\KL(p_c\|r_c)\le\beta_T\mathcal{L}_T+\xi_T.
  \label{eq:mixed_transfer_shift}
\end{equation}
\end{assumption}

\begin{assumption}[Sequential block process]
\label{assump:block_process}
Let $\gamma\in\mathbb{N}_+$, $A_\gamma\in\{0,\ldots,\gamma\}$, and
$\{\mathcal{F}_i\}_{i=0}^{\gamma}$ be the filtration generated by the accepted
prefix, draft tokens, and accept/reject decisions up to position $i$. For each
$i=1,\ldots,\gamma$, $\{A_\gamma\ge i-1\}\in\mathcal{F}_{i-1}$, and $C_i,X_i$
are globally defined random variables. On $\{A_\gamma\ge i-1\}$, $C_i$ is
$\mathcal{F}_{i-1}$-measurable and
$X_i\mid\mathcal{F}_{i-1}\sim q_{C_i}$. On $\{A_\gamma<i-1\}$, $C_i$ and
$X_i$ are arbitrary. Moreover, for each $i=1,\ldots,\gamma$,
\begin{equation}
  \E\!\left[
  \mathbf{1}_{\{A_\gamma\ge i\}}
  \mid \sigma(\mathcal{F}_{i-1},X_i)
  \right]
  =
  \mathbf{1}_{\{A_\gamma\ge i-1\}}a_{C_i}(X_i).
  \label{eq:block_process_rule}
\end{equation}
\end{assumption}

\begin{assumption}[Uniform adaptive positionwise KL]
\label{assump:positionwise}
For each $i\in\{1,\ldots,\gamma\}$,
\begin{equation}
  \KL(q_{C_i}\|p_{C_i})\le\varepsilon_{\mathrm{pos}}
  \quad\text{a.s.\ on }\{A_\gamma\ge i-1\}.
  \label{eq:positionwise_kl}
\end{equation}
\end{assumption}

\begin{lemma}[Acceptance identity]
\label{lem:acceptance_identity}
Under Assumption~\ref{assump:spec_rule},
\begin{equation}
  \alpha(c)=1-\TV(q_c,p_c).
  \label{eq:acceptance_identity}
\end{equation}
\end{lemma}

\begin{proof}
\begin{align}
  \alpha(c)
  &=
  \sum_{x:q_c(x)>0}q_c(x)\min\left\{1,\frac{p_c(x)}{q_c(x)}\right\}\\
  &=
  \sum_{x:q_c(x)>0}\min\{q_c(x),p_c(x)\}\\
  &=
  \sum_{x\in\Vocab}\min\{q_c(x),p_c(x)\}\\
  &=
  \frac{1}{2}
  \sum_{x\in\Vocab}
  \bigl(q_c(x)+p_c(x)-|q_c(x)-p_c(x)|\bigr)\\
  &=
  1-\TV(q_c,p_c).
\end{align}
\end{proof}

\begin{lemma}[Inference-time KL acceptance]
\label{lem:kl_acceptance}
Under Assumption~\ref{assump:spec_rule}, let $\nu$ be a distribution over
contexts. Suppose
\begin{equation}
  \E_{\nu}\KL(q_c\|p_c)\le\varepsilon_{\mathrm{inf}}<\infty.
\end{equation}
Then
\begin{equation}
  \E_{\nu}\alpha(c)
  \ge
  1-\sqrt{\frac{\varepsilon_{\mathrm{inf}}}{2}}.
  \label{eq:kl_acceptance_bound}
\end{equation}
\end{lemma}

\begin{proof}
By Lemma~\ref{lem:acceptance_identity}, Pinsker's inequality, and Jensen's inequality,
\begin{align}
  \E_{\nu}\alpha(c)
  &=
  1-\E_{\nu}\TV(q_c,p_c)\\
  &\ge
  1-\E_{\nu}\sqrt{\frac{1}{2}\KL(q_c\|p_c)}\\
  &\ge
  1-\sqrt{\frac{1}{2}\E_{\nu}\KL(q_c\|p_c)}\\
  &\ge
  1-\sqrt{\frac{\varepsilon_{\mathrm{inf}}}{2}}.
\end{align}
\end{proof}

\begin{lemma}[Teacher bridge with explicit tolerances]
\label{lem:teacher_bridge}
Under Assumptions~\ref{assump:spec_rule} and~\ref{assump:paired_context}, let $\nu$ be a distribution over paired contexts. Suppose that, for finite
$\eta_E,\eta_T\ge0$,
\begin{equation}
  \E_{\nu}\KL(q_c\|r_c)\le\eta_E,\qquad
  \E_{\nu}\KL(p_c\|r_c)\le\eta_T.
  \label{eq:teacher_bridge_tolerances}
\end{equation}
Then
\begin{equation}
  \bar{\alpha}_{\nu}
  \ge
  1-\sqrt{\frac{\eta_E}{2}}
   -\sqrt{\frac{\eta_T}{2}}.
  \label{eq:teacher_bridge_bound}
\end{equation}
\end{lemma}

\begin{proof}
For $\nu$-almost every $c$,
\begin{equation}
  \TV(q_c,p_c)
  \le
  \TV(q_c,r_c)+\TV(p_c,r_c)
  \le
  \sqrt{\frac{\KL(q_c\|r_c)}{2}}
  +
  \sqrt{\frac{\KL(p_c\|r_c)}{2}}.
\end{equation}
Using Lemma~\ref{lem:acceptance_identity},
\begin{align}
  \bar{\alpha}_{\nu}
  &=
  1-\E_{\nu}\TV(q_c,p_c)\\
  &\ge
  1-\E_{\nu}\sqrt{\frac{\KL(q_c\|r_c)}{2}}
   -\E_{\nu}\sqrt{\frac{\KL(p_c\|r_c)}{2}}\\
  &\ge
  1-\sqrt{\frac{\E_{\nu}\KL(q_c\|r_c)}{2}}
   -\sqrt{\frac{\E_{\nu}\KL(p_c\|r_c)}{2}}\\
  &\ge
  1-\sqrt{\frac{\eta_E}{2}}
   -\sqrt{\frac{\eta_T}{2}}.
\end{align}
\end{proof}

\begin{lemma}[Mixed-loss relaxation]
\label{lem:mixed_relaxation}
Under Assumptions~\ref{assump:spec_rule}, \ref{assump:paired_context}, and
\ref{assump:mixed_transfer}, if $0\le\Lloft\le\varepsilon<\infty$, then
\begin{equation}
  \bar{\alpha}_{\nu}
  \ge
  1
  -\sqrt{\frac{\beta_E\varepsilon/\lambda+\xi_E}{2}}
  -\sqrt{\frac{\beta_T\varepsilon/(1-\lambda)+\xi_T}{2}}.
  \label{eq:mixed_relaxation_bound}
\end{equation}
\end{lemma}

\begin{proof}
Since $\mathcal{L}_E,\mathcal{L}_T\ge0$,
\begin{align}
  \lambda\mathcal{L}_E
  &\le
  \lambda\mathcal{L}_E+(1-\lambda)\mathcal{L}_T
  =
  \Lloft
  \le
  \varepsilon,\\
  (1-\lambda)\mathcal{L}_T
  &\le
  \lambda\mathcal{L}_E+(1-\lambda)\mathcal{L}_T
  =
  \Lloft
  \le
  \varepsilon.
\end{align}
Since $\lambda\in(0,1)$, $\mathcal{L}_E\le\varepsilon/\lambda$ and
$\mathcal{L}_T\le\varepsilon/(1-\lambda)$.
Substituting these inequalities into~\eqref{eq:mixed_transfer_shift} gives
\begin{equation}
  \E_{\nu}\KL(q_c\|r_c)
  \le
  \beta_E\varepsilon/\lambda+\xi_E,
  \qquad
  \E_{\nu}\KL(p_c\|r_c)
  \le
  \beta_T\varepsilon/(1-\lambda)+\xi_T.
\end{equation}
Apply Lemma~\ref{lem:teacher_bridge} with
$\eta_E=\beta_E\varepsilon/\lambda+\xi_E$ and
$\eta_T=\beta_T\varepsilon/(1-\lambda)+\xi_T$.
\end{proof}

\begin{lemma}[Accepted-prefix bound]
\label{lem:block_acceptance}
Under Assumptions~\ref{assump:spec_rule}, \ref{assump:block_process}, and
\ref{assump:positionwise}, let
$\delta=\sqrt{\varepsilon_{\mathrm{pos}}/2}$ and
$\alpha_{\mathrm{pos}}=1-\delta$. If $0\le\alpha_{\mathrm{pos}}\le1$, then
\begin{equation}
  \E[A_\gamma]\ge\sum_{i=1}^{\gamma}\alpha_{\mathrm{pos}}^i.
  \label{eq:block_sum_bound}
\end{equation}
If $0\le\alpha_{\mathrm{pos}}<1$, then
\begin{equation}
  \E[A_\gamma]
  \ge
  \frac{\alpha_{\mathrm{pos}}(1-\alpha_{\mathrm{pos}}^\gamma)}
       {1-\alpha_{\mathrm{pos}}}.
  \label{eq:block_geometric_bound}
\end{equation}
For all $\delta\ge0$,
\begin{equation}
  \frac{\E[A_\gamma]}{\gamma}
  \ge
  \max\left\{0,\,1-\frac{\gamma+1}{2}\delta\right\}.
  \label{eq:block_fraction_bound}
\end{equation}
\end{lemma}

\begin{proof}
Fix $i\in\{1,\ldots,\gamma\}$. By Assumption~\ref{assump:block_process} and the tower property,
\begin{align}
  \E\!\left[
  \mathbf{1}_{\{A_\gamma\ge i\}}
  \mid \mathcal{F}_{i-1}
  \right]
  &=
  \E\!\left[
  \E\!\left[
  \mathbf{1}_{\{A_\gamma\ge i\}}
  \mid \sigma(\mathcal{F}_{i-1},X_i)
  \right]
  \mid \mathcal{F}_{i-1}
  \right]\\
  &=
  \E\!\left[
  \mathbf{1}_{\{A_\gamma\ge i-1\}}a_{C_i}(X_i)
  \mid \mathcal{F}_{i-1}
  \right]\\
  &=
  \mathbf{1}_{\{A_\gamma\ge i-1\}}
  \E\!\left[
  a_{C_i}(X_i)
  \mid \mathcal{F}_{i-1}
  \right]\\
  &=
  \mathbf{1}_{\{A_\gamma\ge i-1\}}
  \alpha(C_i).
\end{align}
Lemma~\ref{lem:acceptance_identity}, Pinsker's inequality, and
Assumption~\ref{assump:positionwise} imply
\begin{equation}
  \alpha(C_i)\ge \alpha_{\mathrm{pos}}
  \quad\text{a.s.\ on }\{A_\gamma\ge i-1\}.
\end{equation}
Therefore
\begin{align}
  \Pr(A_\gamma\ge i)
  &=
  \E\!\left[
  \E\!\left[
  \mathbf{1}_{\{A_\gamma\ge i\}}
  \mid\mathcal{F}_{i-1}
  \right]
  \right]\\
  &\ge
  \alpha_{\mathrm{pos}}\,\Pr(A_\gamma\ge i-1).
\end{align}
Since $\Pr(A_\gamma\ge0)=1$, induction gives
\begin{equation}
  \Pr(A_\gamma\ge i)\ge \alpha_{\mathrm{pos}}^i,
  \qquad i=1,\ldots,\gamma.
\end{equation}
Since $A_\gamma\in\{0,\ldots,\gamma\}$,
\begin{equation}
  \E[A_\gamma]
  =
  \sum_{i=1}^{\gamma}\Pr(A_\gamma\ge i)
  \ge
  \sum_{i=1}^{\gamma}\alpha_{\mathrm{pos}}^i,
\end{equation}
which gives~\eqref{eq:block_sum_bound}. The finite geometric sum gives
\eqref{eq:block_geometric_bound}. For~\eqref{eq:block_fraction_bound}, if
$0\le\delta\le1$, then Bernoulli's inequality gives
$\bigl(1-\delta\bigr)^i\ge1-i\delta$ and
\begin{equation}
  \frac{\E[A_\gamma]}{\gamma}
  \ge
  \frac{1}{\gamma}\sum_{i=1}^{\gamma}(1-i\delta)
  =
  1-\frac{\gamma+1}{2}\delta.
\end{equation}
For all $\delta\ge0$, $\E[A_\gamma]/\gamma\ge0$. Combining this nonnegativity with the preceding linear bound when $0\le\delta\le1$ proves~\eqref{eq:block_fraction_bound}; when $\delta>1$, the maximum is $0$ because $1-(\gamma+1)\delta/2<0$.
\end{proof}

\begin{proof}[Proof of Theorem~\ref{thm:main}]
The definitions of $a_c$, $\alpha(c)$, and the paired kernels instantiate
Assumptions~\ref{assump:spec_rule} and~\ref{assump:paired_context}.
Equation~\eqref{eq:main_branch_acceptance} follows from
Lemma~\ref{lem:teacher_bridge} with $\eta_E=\varepsilon_E$ and
$\eta_T=\varepsilon_T$. The mixed hypotheses in
\eqref{eq:main_loft_loss}--\eqref{eq:main_transfer} instantiate
Assumption~\ref{assump:mixed_transfer}, so
\eqref{eq:main_mixed_acceptance} follows from
Lemma~\ref{lem:mixed_relaxation}. The block hypotheses in
\eqref{eq:main_block_process}--\eqref{eq:main_positionwise} instantiate
Assumptions~\ref{assump:block_process} and~\ref{assump:positionwise}, so
\eqref{eq:main_block_sum_bound}, \eqref{eq:main_block_geometric_bound}, and
\eqref{eq:main_block_bound} follow from Lemma~\ref{lem:block_acceptance}.
\end{proof}

\begin{remark}[Scope]
All results are conditional on the stated KL and transfer assumptions. The
mixed LoFT bound is informative when $\beta_E,\beta_T$ are moderate,
$\xi_E,\xi_T$ are small, and $\lambda$ is bounded away from $0$ and $1$.
Otherwise the inequalities remain valid but can become vacuous.
\end{remark}

\section{Discussion about Qwen3 and Qwen3.5}
\label{sec:appendix_qwen3/3p5}
The proposed method \ours{} could be used in general VLMs that follow the ``ViT-Projector-LM'' architecture. Here are two models that need to be discussed.

The first is the Qwen3-VL series model~\citep{qwen3-vl}. Qwen3-VL models still follow the typical ``ViT-Projector-LM'' architecture but use DeepStack~\citep{meng2024deepstack} that merges features from different layers of ViT into the first layers of the language model. Here we simply use the same selected token indices for features of early ViT layers and this strategy does not increase additional computation or memory required. We found that our simple strategy could work well and maintain accuracy. We use Qwen3-VL-8B(-Instruct)~\citep{qwen3-vl} and evaluate it with 10\% and 20\% vision tokens on MMMU~\citep{mmmu}, MMBench(-dev-en-v1.1)~\citep{mmbench}, RealWorldQA~\footnote{\url{https://huggingface.co/datasets/xai-org/RealworldQA}}, and MMstar~\citep{mmstar}. We follow the official guide to set top-k to 20, top-p to 0.8, temperature to 0.7, presence-penalty to 1.5 and output length to 16384 for sampling tokens and report average results on five runs. Results are shown in~\cref{tab:exp_qwen3_8b}. It shows that \oursToken{} still works with VLMs with DeepStack~\citep{meng2024deepstack} even with the simplest strategy. As for exploring other strategies, we leave it for future work.

For Qwen3.5, it is not trivial to adopt it for Qwen3.5 models with linear attention such as Gated DeltaNet~\citep{yang2025gated} for self-speculative decoding. To integrate speculative decoding into linear attention models is out of the scope of this paper and we leave it for future research.

\begin{table}[t]
    \centering
    \caption{Training hyperparameters.}
    \rowcolors{1}{}{mygray}
    \begin{tabular}{lcc}
    \toprule
     & \textbf{Stage 1} & \textbf{Stage 2} \\
    \midrule
    GPU & \multicolumn{2}{c}{8 $\times$ NVIDIA A800} \\
    Optimizer & \multicolumn{2}{c}{AdamW} \\
    Weight decay & \multicolumn{2}{c}{0} \\
    Optimizer parameters & \multicolumn{2}{c}{$\beta_1=0.9$, $\beta_2=0.98$} \\
    Batch size & 128 & 64 \\
    Learning rate schedule & Cosine decay & Constant \\
    Learning rate & $5e^{-5}$ & $1e^{-6}$ \\
    Learning rate warm-up & Linear & - \\
    Warm-up rate & 0.03 & - \\
    \# Epoch / iteration & 1 epoch & 200 steps \\
    \# Rollout & - & 1 \\
    Sampling temperature & - & 0.8 \\
    Top-p & - & 0.95 \\
    Attention backend & \multicolumn{2}{c}{FlashAttention-2} \\
    Max generation length & - & 2048 \\
    Update parameters & $h_{\varphi}$ &  $h_{\varphi}$, $p_{\theta}$\\
    Gradient Clip Norm & \multicolumn{2}{c}{1.0} \\
    Training backend & \multicolumn{2}{c}{FSDP2} \\
    Rollout backend & - & SGLang \\
    \bottomrule
    \end{tabular}
\label{tab:training_hyperparameters}
\end{table}

\begin{table*}[t]
\centering
\tablestyle{2.8pt}{1.2}
\caption{Performance Comparison on LLaVA-1.5-7B. Results of other baselines are from MMTok~\citep{dong2026mmtok} and TwigVLM~\citep{shao2025growing}.}
\resizebox{\linewidth}{!}{
\begin{tabular}{lcccccccccc}
\toprule
\textbf{Method} & \textbf{GQA} & \textbf{MMB} & \textbf{MME} & \textbf{POPE} & \textbf{SQA} & \textbf{VQA}$^{\text{V2}}$ & \textbf{VQA}$^{\text{Text}}$ & \textbf{MMMU} & \textbf{SEED} & \textbf{Avg}. \\
\midrule
Metric & Acc. & Acc. & P+C & F1 & Acc. & Acc.             & Acc.                & Acc. & Acc. & Rel. Acc.(\%)\\ 
\midrule
\multicolumn{11}{c}{\cellcolor{mygray} \textit{Upper Bound, 576 Tokens}} \\
LLaVA-1.5-7B & 61.9 & 64.7 & 1862 & 85.9 & 69.5 & 78.5 & 58.2 & 36.3 & 58.6 & 100 \\
\midrule
\multicolumn{11}{c}{\cellcolor{mygray} \textit{Retain 192 Tokens} $\downarrow$ 67\%} \\
    FastV               & 52.7 & 61.2 & 1612 & 64.8 & 67.3 & 67.1 & 52.5 & 34.3 & 57.1 & 89.6 \\
    SparseVLM           & 57.6 & 62.5 & 1721 & 83.6 & 69.1 & 75.6 & 56.1 & 33.8 & 55.8 & 95.5 \\
    VisionZip           & 59.3 & 63.0 & 1783 & 85.3 & 68.9 & 76.8 & 57.3 & 36.6 & 56.4 & 97.9 \\
    DivPrune            & 60.0 & 62.5 & 1762 & 87.0 & 68.7 & 76.9 & 57.0 & 35.4 & 58.7 & 98.0 \\
    VisionZip$\ddagger$ & 60.1 & 63.4 & 1834 & 84.9 & 68.2 & 77.4 & 57.8 & 36.2 & 57.1 & 98.4 \\
    MMTok               & 60.1 & 63.4 & 1774 & 86.4 & 68.8 & 77.1 & 57.7 & 36.3 & 59.2 & 98.7 \\
    TwigVLM             & 61.2 & 64.0 & 1848 & 87.2 & 68.8 & 78.1 & 58.0 & 36.6 & - & - \\
    \ours               & 61.7 & 64.2 & 1858 & 87.0 & 69.2 & 78.5 & 58.0 & 36.3 & 59.4 & 100.1\\ 
\midrule
\multicolumn{11}{c}{\cellcolor{mygray} \textit{Retain 128 Tokens} $\downarrow$ 78\%} \\
    FastV               & 49.6 & 56.1 & 1490 & 59.6 & 60.2 & 61.8 & 50.6 & 34.9 & 55.9 & 84.4 \\
    SparseVLM           & 56.0 & 60.0 & 1696 & 80.5 & 67.1 & 73.8 & 54.9 & 33.8 & 53.4 & 92.9 \\
    VisionZip           & 57.6 & 62.0 & 1762 & 83.2 & 68.9 & 75.6 & 56.8 & 37.9 & 54.9 & 96.8 \\
    DivPrune            & 59.3 & 62.0 & 1718 & 86.7 & 68.7 & 76.0 & 56.1 & 35.6 & 57.0 & 96.9 \\
    VisionZip$\ddagger$ & 58.9 & 62.6 & 1823 & 83.7 & 68.3 & 76.6 & 57.0 & 37.3 & 55.8 & 97.7 \\
    MMTok               & 59.3 & 62.3 & 1779 & 86.3 & 68.8 & 76.4 & 57.0 & 35.7 & 58.6 & 97.8 \\
    TwigVLM             & 60.6 & 63.5 & 1818 & 86.6 & 69.5 & 77.9 & 57.8 & 36.6 & - & - \\
    \ours               & 61.2 & 63.8 & 1840 & 87.0 & 69.0 & 78.2 & 58.0 & 36.1 & 59.0 & 99.6\\
\midrule
\multicolumn{11}{c}{\cellcolor{mygray} \textit{Retain 64 Tokens} $\downarrow$ 89\%} \\
    FastV               & 46.1 & 48.0 & 1256 & 48.0 & 51.1 & 55.0 & 47.8 & 34.0 & 51.9 & 75.6 \\
    SparseVLM           & 52.7 & 56.2 & 1505 & 75.1 & 62.2 & 68.2 & 51.8 & 32.7 & 51.1 & 86.9 \\
    VisionZip           & 55.1 & 60.1 & 1690 & 77.0 & 69.0 & 72.4 & 55.5 & 36.2 & 52.2 & 93.2 \\
    DivPrune            & 57.8 & 59.3 & 1674 & 85.6 & 68.1 & 74.1 & 54.7 & 35.6 & 55.1 & 94.8 \\
    VisionZip$\ddagger$ & 57.0 & 61.5 & 1756 & 80.9 & 68.8 & 74.2 & 56.0 & 35.6 & 53.4 & 95.0 \\
    MMTok               & 58.3 & 61.2 & 1715 & 85.8 & 69.2 & 75.2 & 56.0 & 36.1 & 57.2 & 96.6 \\
    TwigVLM             & 58.8 & 60.4 & 1760 & 82.7 & 70.0 & 75.6 & 55.8 & 35.9 & - & -\\
    \ours              & 59.4 & 62.8 & 1800 & 86.3 & 68.8 & 77.4 & 56.2 & 36.1 & 58.8 & 98.3\\
\bottomrule
\end{tabular}
}
\label{tab:exp_llava1p5_7b_image}
\end{table*}
\begin{table*}[t]
    \centering
    \tablestyle{2.8pt}{1.2}
    \caption{Performance Comparison on  LLaVAOneVision.}
    \resizebox{\linewidth}{!}{
        \begin{tabular}{l c c c c c c c c c c}
            \toprule
            \multirow{2}{*}{\textbf{Method}} & \multicolumn{4}{c}{\textbf{VideoMME}} & \multicolumn{2}{c}{\textbf{EgoSchema}} & \multirow{2}{*}{\textbf{\makecell{LongVideo \\ Bench}}} & \multirow{2}{*}{\textbf{MVBench}} & \multicolumn{2}{c}{\textbf{Avg}.} \\
            \cmidrule(lr){2-5} \cmidrule(lr){6-7} \cmidrule(lr){10-11}
            & Short & Medium & Long & Overall & Subset & Total &  & & Acc. & Rel. Acc. (\%) \\
            \midrule
            \multicolumn{11}{c}{\cellcolor{mygray} \textit{100\% Tokens}} \\
            LLaVAOneVision & 69.9 & 56.7 & 48.9 & 58.5 & 62.2 & 60.3 & 56.6 & 58.3 & 58.4 & 100.0 \\
            \midrule
            \multicolumn{11}{c}{\cellcolor{mygray} \textit{Retain 25\% Tokens}} \\
            FastV      & 68.1 & 54.7 & 46.8 & 56.5 & 60.4 & 57.8 & 55.4 & 56.4 & 56.5 & 96.7 \\
            VisionZip  & 68.8 & 57.3 & 48.2 & 58.1 & 63.0 & 60.4 & 56.4 & 57.8 & 58.2 & 99.7 \\
            PruneVID   & 67.3 & 54.8 & 47.2 & 56.4 & 61.0 & 58.1 & 55.4 & 56.8 & 56.7 & 97.1 \\
            FastVID    & 69.9 & 56.3 & 47.4 & 57.9 & 61.2 & 59.5 & 55.9 & 58.1 & 57.8 & 99.0 \\
            FlashVID   & 71.2 & 57.0 & 49.3 & 59.2 & 63.4 & 60.4 & 56.8 & 58.0 & 58.6 & 100.3 \\
            \ours      & 72.4 & 58.0 & 51.2 & 60.5 & 64.6 & 62.0 & 58.5 & 59.6 & 60.2 & 103.1 \\
            \midrule
            \multicolumn{11}{c}{\cellcolor{mygray} \textit{Retain 20\% Tokens}} \\
            FastV      & 66.3 & 53.9 & 46.9 & 55.7 & 60.6 & 57.6 & 56.0 & 56.0 & 56.3 & 96.4 \\
            VisionZip  & 68.6 & 57.0 & 48.3 & 58.0 & 62.0 & 60.0 & 55.4 & 57.6 & 57.7 & 98.8 \\
            PruneVID   & 67.2 & 53.9 & 48.2 & 56.4 & 63.2 & 60.2 & 55.2 & 56.2 & 57.0 & 97.6 \\
            FastVID    & 69.9 & 56.3 & 47.4 & 57.9 & 61.2 & 59.5 & 55.9 & 58.1 & 57.9 & 99.1 \\
            FlashVID   & 70.1 & 55.4 & 48.9 & 58.2 & 63.0 & 60.1 & 58.5 & 58.2 & 58.7 & 100.5 \\
            \ours      & 72.4 & 58.1 & 51.0 & 60.5 & 63.8 & 63.8 & 60.2 & 59.4 & 61.0 & 104.5 \\
            \midrule
            \multicolumn{11}{c}{\cellcolor{mygray} \textit{Retain 15\% Tokens}} \\            
            FastV      & 64.6 & 54.0 & 45.3 & 54.6 & 59.8 & 56.6 & 54.8 & 55.0 & 55.2 & 94.5 \\
            VisionZip  & 63.8 & 54.6 & 48.3 & 55.6 & 62.8 & 60.0 & 54.1 & 53.5 & 55.8 & 95.5 \\
            PruneVID   & 67.2 & 52.8 & 46.7 & 56.1 & 61.6 & 57.7 & 54.5 & 55.1 & 55.7 & 95.4 \\
            FastVID    & 69.7 & 55.8 & 47.7 & 57.7 & 58.8 & 58.9 & 56.7 & 58.2 & 57.9 & 99.1 \\
            FlashVID   & 69.6 & 56.0 & 48.9 & 58.2 & 62.8 & 60.4 & 57.5 & 57.9 & 58.5 & 100.2 \\
            \ours      & 71.0 & 57.2 & 50.9 & 59.7 & 63.4 & 62.5 & 59.5 & 58.8 & 60.1 & 102.9 \\
            \midrule
            \multicolumn{11}{c}{\cellcolor{mygray} \textit{Retain 10\% Tokens}} \\            
            FastV      & 60.9 & 52.2 & 44.9 & 52.7 & 59.0 & 56.0 & 52.4 & 53.4 & 53.6 & 91.8 \\
            VisionZip  & 60.3 & 52.9 & 46.7 & 53.3 & 61.6 & 58.5 & 49.4 & 54.8 & 54.0 & 92.5 \\
            PruneVID   & 65.9 & 52.8 & 45.6 & 54.7 & 60.0 & 57.2 & 54.0 & 53.7 & 54.9 & 94.0 \\
            FastVID    & 68.1 & 55.7 & 47.8 & 57.2 & 58.8 & 58.7 & 55.7 & 57.0 & 57.1 & 97.8 \\
            FlashVID   & 67.3 & 57.1 & 49.0 & 57.8 & 62.4 & 60.0 & 56.5 & 57.4 & 57.9 & 99.1 \\
            \ours      & 69.1 & 56.8 & 50.2 & 58.7 & 63.0 & 61.8 & 58.4 & 58.3 & 59.3 & 101.5 \\
            \bottomrule
        \end{tabular}
    }
    \label{tab:exp_llavaov_7b_video}
\end{table*}
\begin{table*}[t]
    \centering
    \tablestyle{2.8pt}{1.2}
    \caption{Results on video understanding tasks with LLaVA-Video}
    \resizebox{\linewidth}{!}{
        \begin{tabular}{l c c c c c c c c c c}
            \toprule
            \multirow{2}{*}{\textbf{Method}} & \multicolumn{4}{c}{\textbf{VideoMME}} & \multicolumn{2}{c}{\textbf{EgoSchema}} & \multirow{2}{*}{\textbf{\makecell{LongVideo \\ Bench}}} & \multirow{2}{*}{\textbf{MVBench}} & \multicolumn{2}{c}{\textbf{Avg}.} \\
            \cmidrule(lr){2-5} \cmidrule(lr){6-7} \cmidrule(lr){10-11}
            & Short & Medium & Long & Overall & Subset & Total &  & & Acc. & Rel. Acc. (\%) \\
            \midrule
            \multicolumn{11}{c}{\cellcolor{mygray} \textit{100\% Tokens}} \\
           LLaVA-Video & 77.0 & 62.1 & 53.3 & 64.2 & 59.4 & 57.3 & 59.5 & 61.9 & 60.7 & 100.0 \\
            \midrule
            \multicolumn{11}{c}{\cellcolor{mygray} \textit{Retain 25\% Tokens}} \\
            FastV      & 71.7 & 59.2 & 50.9 & 60.6 & 56.0 & 54.8 & 56.4 & 59.1 & 57.7 & 95.1 \\
            VisionZip  & 74.0 & 60.3 & 52.9 & 62.4 & 59.0 & 57.0 & 58.3 & 60.0 & 59.4 & 97.9 \\
            FastVID    & 74.7 & 60.1 & 53.6 & 62.8 & 57.4 & 55.4 & 58.2 & 60.5 & 59.2 & 97.5 \\
            FlashVID   & 74.2 & 61.4 & 51.6 & 62.4 & 59.2 & 56.6 & 59.1 & 60.2 & 59.6 & 98.2 \\
            \ours      & 75.6 & 61.8 & 53.0 & 63.5 & 60.0 & 57.2 & 60.2 & 61.4 & 60.6 & 99.8 \\
            \midrule
            \multicolumn{11}{c}{\cellcolor{mygray} \textit{Retain 20\% Tokens}} \\
            FastV      & 69.3 & 58.3 & 49.9 & 59.2 & 54.8 & 54.1 & 56.0 & 58.4 & 56.9 & 93.7 \\
            VisionZip  & 72.3 & 59.6 & 53.3 & 61.7 & 59.0 & 56.4 & 58.0 & 59.8 & 59.0 & 97.2 \\
            FastVID    & 74.6 & 60.8 & 52.3 & 62.6 & 57.0 & 55.0 & 57.1 & 60.2 & 58.7 & 96.7 \\
            FlashVID   & 74.1 & 60.0 & 52.3 & 62.2 & 58.4 & 56.4 & 58.7 & 59.8 & 59.3 & 97.7 \\
            \ours      & 74.8 & 61.1 & 52.9 & 62.9 & 58.8 & 57.0 & 59.4 & 61.2 & 60.1 & 99.0 \\
            \midrule
            \multicolumn{11}{c}{\cellcolor{mygray} \textit{Retain 15\% Tokens}} \\
            FastV      & 67.9 & 56.9 & 50.8 & 58.5 & 52.8 & 53.1 & 54.5 & 57.5 & 55.9 & 92.1 \\
            VisionZip  & 72.9 & 58.1 & 51.9 & 61.0 & 58.6 & 55.7 & 57.2 & 59.6 & 58.4 & 96.2 \\
            FastVID    & 73.4 & 58.1 & 51.8 & 61.1 & 56.8 & 54.1 & 57.7 & 60.3 & 58.3 & 96.0 \\
            FlashVID   & 73.8 & 59.6 & 52.1 & 61.8 & 57.8 & 55.8 & 58.3 & 60.4 & 59.1 & 97.4 \\
            \ours      & 74.6 & 60.9 & 52.8 & 62.8 & 58.6 & 56.5 & 58.9 & 61.0 & 59.8 & 98.5 \\
            \midrule
            \multicolumn{11}{c}{\cellcolor{mygray} \textit{Retain 10\% Tokens}} \\
            FastV      & 64.3 & 53.8 & 49.2 & 55.8 & 50.6 & 51.1 & 53.6 & 56.2 & 54.2 & 89.3 \\
            VisionZip  & 69.4 & 57.9 & 51.2 & 59.5 & 54.4 & 53.9 & 54.5 & 58.5 & 56.6 & 93.2 \\
            FastVID    & 71.8 & 57.3 & 50.2 & 59.8 & 54.8 & 52.4 & 56.9 & 59.3 & 57.1 & 94.1 \\
            FlashVID   & 72.2 & 59.1 & 51.2 & 60.9 & 57.2 & 54.9 & 57.7 & 59.3 & 58.2 & 95.9 \\
            \ours      & 73.2 & 60.7 & 52.0 & 62.0 & 58.0 & 56.1 & 58.6 & 60.4 & 59.3 & 97.7 \\
            \bottomrule
        \end{tabular}
    }
    \label{tab:exp_llavavideo_7b_video}
\end{table*}

\begin{table}[t]
\centering
\small
\caption{Latency statistics per sample on MVBench with Qwen2.5-VL-7B. TTFT denotes time-to-first-token and TPS denotes tokens per second during the decoding stage.}
\label{tab:latency_stat}
\begin{tabular}{lccccc}
\toprule
       & ViT \& projector & Token Pruning & LM Prefill & TTFT & \# Vision Tokens \\
      & ms               & ms            & ms         &  ms   & -- \\
\midrule
Baseline & 357.9 & -- & 288.6 & 646.5 & 3815 \\
FlashVID & 357.9 & 48 & 54.7 (5.3x) & 460.6 (1.4x) & 382 \\
\ours    & 357.9 & 11 & 54.7 (5.3x) & 423.6 (1.5x) & 382 \\
\bottomrule
\end{tabular}

\begin{tabular}{lccc}
    \toprule
             & TPS    &    Decoding Time  &  Decoding Time w/CoT \\
             & token/s & ms & ms \\
    \midrule
    Baseline & 59.5  & 103 & 1859 \\
    FlashVID & 60.0  & 102 & 1962 \\
    \ours    & 116.7(1.96x) & 52.5 & 1011 \\
    \bottomrule
\end{tabular}

\end{table}
\begin{table}[t]
\centering
\caption{Results with Qwen3-VL-8B.}
\label{tab:exp_qwen3_8b}
    \begin{tabular}{lcccc}
    \toprule
     &  \textbf{MMMU} & \textbf{MMBench} & \textbf{RealWorldQA} & \textbf{MMstar} \\
     \midrule
      Qwen3-VL-8B                & 69.6 & 85.0 & 71.5 & 70.9 \\
      \oursToken{} (20\% tokens) & 71.2 & 83.4 & 70.8 & 70.4\\
      \oursToken{} (10\% tokens) & 70.6 & 81.7 & 69.2 & 69.8 \\
    \bottomrule
    \end{tabular}
\end{table}

\section{Limitations and Social Impact}
\label{sec:appendix_limitation_social_impact}
\subsection{Limitations.}
While \oursToken{} and LoFT are effective at accelerating inference of VLMs, they require training models with additional computation. However, only one training is required. After that, inference acceleration could benefit models all the time. In addition, on some tasks, such as OCR, reducing the number of vision tokens leads to unignorable performance degradation. While effective with self-speculative decoding, it is non-trivial to adopt it to models with linear attention. Finally, due to the large computation cost, we did not report error bars because it would be too computationally expensive.

\subsection{Social Impact}
\paragraph{Positive impacts.} 
We study the inference acceleration of VLMs, which makes large-scale foundation models more efficient and accessible in the real world.
\paragraph{Negative impacts.}
This paper does not inherently involve or encourage applications with direct negative societal impacts. We focus on a generic improvement in the field of machine learning, particularly in the inference acceleration of VLMs.

\end{document}